\documentclass[10pt,twocolumn,letterpaper]{article}

\usepackage[pagenumbers]{cvpr} % To force page numbers, e.g. for an arXiv version
\usepackage{pifont}
\usepackage{multirow}
\newcommand{\cmark}{\ding{51}}
\newcommand{\xmark}{\ding{55}}
\usepackage{booktabs,graphicx}
\usepackage{pifont}
\usepackage{capt-of}
\usepackage{tabularx}
\newcommand{\Envelope}{\ding{41}}

\definecolor{cvprblue}{rgb}{0.21,0.49,0.74}
\usepackage[pagebackref,breaklinks,colorlinks,allcolors=cvprblue]{hyperref}

\def\confName{CVPR}
\def\confYear{2027}

\title{iPAD: Intrinsic Harmonization with Physically Anchored Diffusion for Realistic Image Compositing}

\author{Chenxin Zheng, Lechao Cheng\Envelope, Shengeng Tang, Yimin Liu, Tianrui Hui, Nan Pu, Zhun Zhong\Envelope\\\\
Hefei University of Technology, Hefei, China
}

\begin{document}
 \maketitle
\footnotetext{Corresponding Author: chenglc@hfut.edu.cn, zhunzhong007@gmail.com}

\begin{abstract}
Realistic image compositing requires jointly resolving foreground appearance, illumination, and cast-shadow consistency. These factors are mutually constrained: appearance adjustment alone cannot correct lighting mismatch, while unconstrained shadow generation may improve local realism but violate scene geometry. We therefore propose Intrinsic Harmonization with Physical-Anchor Diffusion (iPAD), a unified coarse-to-fine framework for shadow-aware image compositing. iPAD first harmonizes the foreground in intrinsic albedo space and estimates background illumination using an environment-aware spherical-harmonic representation to relight the foreground consistently with the scene. It then combines the reconstructed scene geometry with the estimated illumination direction to construct a physically grounded coarse shadow prior that encodes shadow direction, contact region, and global layout. Conditioned on this prior, a diffusion model refines the shadow by recovering soft boundaries and realistic local appearance. By constraining global shadow structure with geometry while delegating fine-scale appearance synthesis to diffusion, iPAD balances physical plausibility and visual realism. Experiments on the DESOBAv2 benchmark and real-world compositing cases demonstrate that iPAD achieves stronger shadow structural fidelity while improving the perceived coherence of foreground appearance, illumination, and cast shadows in the final composites.
\end{abstract}
\section{Introduction}

High-fidelity image compositing~\citep{niu2021making} aims to seamlessly insert a foreground object into a target background while preserving visual realism and physical consistency, with applications in image editing~\citep{perez2023poisson,brooks2023instructpix2pix,liu2023text}, digital content creation~\citep{song2023objectstitch}, virtual advertising~\citep{niu2021making}, and augmented reality~\citep{liu2020arshadowgan}.

\begin{figure}
    \centering
    \includegraphics[trim=0.6cm 1cm 5.5cm 0, clip,width=\linewidth]{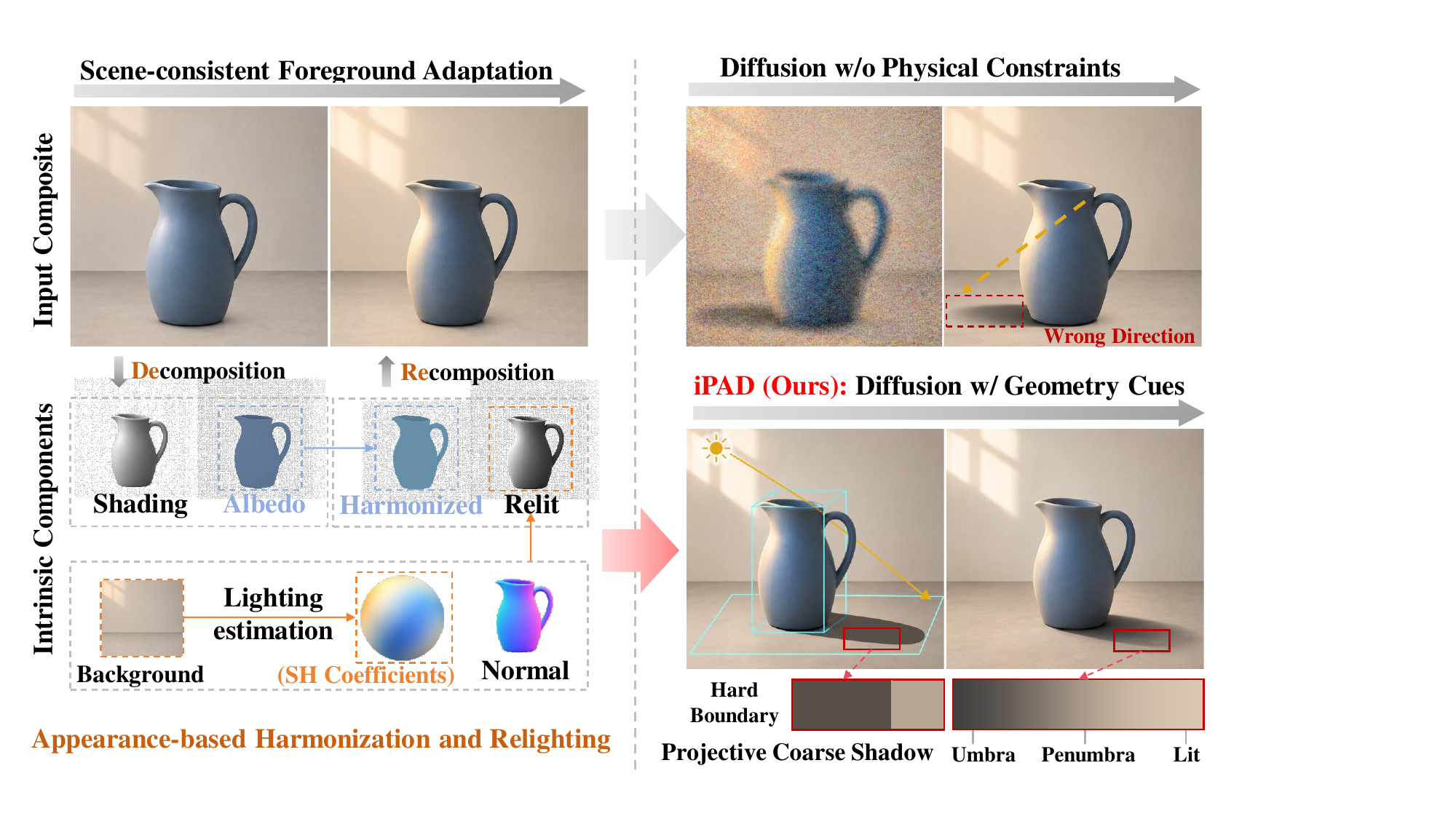}
    \vspace{-6mm}
    \caption{
        \textbf{Left:} iPAD harmonizes the foreground albedo and relights the object under illumination estimated from the target background.
        \textbf{Top right:} The illustrative failure shows how unanchored diffusion can produce a visually plausible shadow that extends in a direction inconsistent with the scene lighting.
        \textbf{Bottom right:} iPAD projects the reconstructed 3D geometry along the estimated light direction to obtain a coarse, hard-edged cast shadow. This projection anchors the global shadow layout, while diffusion refines the boundary into a gradual transition from umbra through penumbra to the lit region.
    }
    \vspace{-6mm}
    % \caption{iPAD harmonizes albedo and relights the foreground using estimated background lighting for scene-consistent adaptation. While diffusion without physical constraints may generate shadows with incorrect directions, iPAD anchors shadow structure with a projective coarse shadow derived from geometry cues and lighting. Diffusion refines hard boundaries into natural umbra–penumbra–lit transitions, ensuring consistent appearance, lighting, and cast shadows.}
    
    \label{fig:teaser}
\end{figure}

Conventional approaches tackle this problem by decomposing the input image into intrinsic components followed by processing each of the factors, e.g. harmonizing the albedo and relighting the object shading with estimated light information, then recomposing the intrinsic components to form the final image composition (cf. left part of Figure~\ref{fig:teaser}). This line of appearance-based approaches~\citep{perez2023poisson,reinhard2001color} usually works well for most scenarios without a well-defined light source (for example, ambient light). However, rendering cast shadows for image compositing typically incurs substantial computational cost.

To alleviate this issue, recent advances~\citep{song2023objectstitch,yu2024cfdiffusion,liu2024shadow} have explored diffusion models to \textit{generate} a visually plausible soft shadow that compensates for deficiencies in this part. This approach has been confirmed to open up a new avenue for addressing this problem.
But a frequent pitfall is that the generated shadows can be somewhat paradoxical: indeed, they look remarkably lifelike, yet they fail to adhere to basic physical principles (cf. top right in Figure~\ref{fig:teaser}). Although recent approaches have incorporated physical guidance into the learned generation of shadows~\citep{hu2025embedding}, they typically still perform shadow reasoning directly on the input composite. Our experiments showcase that directly porting diffusion models into cast shadow generation always incurs undesirable artifacts. This motivates us to reconsider two questions: \ding{182} how can we derive the physically anchored prior from the scene that is tailored for diffusion ? \ding{183} how can this prior guide the diffusion process to preserve the global shadow layout while refining the penumbra?

Let us delve into the cast shadow phenomenon. A cast shadow forms when a foreground object blocks direct light from reaching a receiving surface. This occlusion depends on the relative geometry of the light source, the object, and the receiving surface. Thus, the key to the first question is to recover the 3D geometry of the inserted object and estimate the dominant direction of direct illumination whenever possible. Secondly, the coarse shadow should guide the shadow direction and spatial layout during diffusion. Instead of having the diffusion model infer shadow structure from scratch, we use the projected shadow as a structural prior to encourage refinement to follow its overall direction, while allowing adjustments to shadow shape, boundary softness, and local appearance. 

Building upon the analysis above, we propose \textbf{Intrinsic Harmonization with Physical-Anchor Diffusion (iPAD)}, a coarse-to-fine framework for shadow-aware image harmonization. 
% Different from existing studies, we propose to leverage physical priors to anchor the diffusion process. 
Specifically, we perform intrinsic foreground harmonization and environment-aware relighting to reduce source-scene appearance and illumination discrepancies. It then combines the reconstructed scene geometry with the estimated illumination direction to explicitly construct a coarse shadow prior that anchors shadow direction, contact relationship, and global layout. Conditioned on this scene-consistent representation and physical anchor, a diffusion model refines the appearance and details of local shadows. 

Unlike existing diffusion-based shadow generation methods, including geometry-guided approaches~\citep{zhao2025shadow,hu2025embedding}, iPAD first harmonizes and relights the foreground, then constructs a coarse shadow prior through explicit physical projection, rather than relying solely on learned geometric guidance or inferring shadows from an unadapted composite. This design couples scene-consistent foreground adaptation with physical shadow anchoring, while generative refinement recovers boundary transitions and local appearance.

Our main contributions are as follows.
\begin{itemize}
% \item We formulate \textbf{shadow-aware image harmonization} as a progressive scene-consistency problem, adapting foreground appearance and illumination before modeling cast-shadow interaction with the target scene.

% \item We propose \textbf{Intrinsic Harmonization with Physical-Anchor Diffusion (iPAD)}, which explicitly constructs a geometry- and illumination-guided coarse shadow prior through physical projection, anchoring global shadow structure before diffusion refinement.
\item We propose \textbf{Intrinsic Harmonization with Physical-Anchor Diffusion (iPAD)}, which first aligns foreground illumination with the background, then explicitly constructs a geometry- and illumination-guided coarse shadow prior through physical projection, providing a structural anchor for global shadow layout before diffusion refinement.

\item Experiments in benchmark and real-world scenarios demonstrate improved shadow structural fidelity and perceptual scene coherence, validating the effectiveness and robustness of physical anchoring.

\end{itemize}
\section{Related Work}

% \begin{figure*}[t]
% \centering
% \includegraphics[width=\textwidth]{assets/pipeline.pdf}
% \caption{Overview of the proposed Intrinsic Harmonization with Physical-Anchor Diffusion (iPAD) framework. The framework first obtains an illumination-consistent representation, constructs a geometry-guided shadow prior, and refines shadows with diffusion.}
% \label{fig:pipeline}
% \vspace{-10pt}
% \end{figure*}

\subsection{High-Fidelity Image Compositing}

High-fidelity image compositing~\citep{niu2021making} aims to insert foreground objects into target scenes with natural visual integration. Early approaches mainly rely on low-level image-space adjustments~\citep{perez2023poisson,reinhard2001color}, such as color transfer and tone correction. Although effective for reducing appearance discrepancy, these methods lack explicit modeling of illumination and shadow formation, limiting their reliability under complex lighting conditions~\citep{tsai2017deep}.

Subsequent illumination-aware and intrinsic-based methods~\citep{cheng2018intrinsic, bell2014intrinsic,careagaCompositing} decompose images into albedo and shading to enable more controllable foreground adaptation and relighting~\citep{barron2014shape,cong2020dovenet}. However, they mainly focus on the foreground itself and pay limited attention to its illumination-dependent interaction with the surrounding scene through cast shadows~\citep{careagaCompositing,yu2024cfdiffusion}.

More recently, generative methods have improved visual naturalness and detail synthesis in compositing~\citep{song2023objectstitch,yu2024cfdiffusion}. Nevertheless, shadow generation from an unadapted composite may still be affected by source-scene appearance and illumination cues retained in the inserted foreground. In contrast, iPAD treats foreground adaptation as a prerequisite for shadow reasoning, establishing scene-consistent appearance and illumination before modeling cast-shadow interaction.

\subsection{Shadow-Aware Image Harmonization}

Shadows provide essential cues about object placement, scene geometry, and illumination in realistic compositing~\citep{zhou2024foreground,zhao2025shadow}. Existing shadow generation methods broadly follow physics-based or data-driven paradigms~\citep{zhang2019shadowgan,liu2024shadow}.

Physics-based approaches~\citep{guennebaud2006real,jin2021dc,zhou2024foreground} use geometric and illumination information to determine shadow projection and global structure. However, simplified physical assumptions and imperfect scene estimation often lead to rigid shadows with limited local appearance realism~\citep{zhou2024foreground}. In contrast, data-driven approaches~\citep{zhang2019shadowgan,hong2022shadow,tao2024shadow,hu2019mask,liu2020arshadowgan} provide flexible appearance synthesis but may suffer from inaccurate shadow structure, contact relationships, or spatial alignment due to limited explicit geometric control~\citep{liu2024shadow,zhao2025shadow}.

Recent geometry-aware and physics-guided methods introduce geometric and illumination cues to improve shadow plausibility~\citep{zhao2025shadow,hu2025embedding}. However, their training samples typically preserve the original appearance and illumination relationships between foreground and background within the same scene, whereas foregrounds in cross-scene composites may retain lighting cues from their source scenes that conflict with the target scene. Such inconsistencies can compromise geometry estimation and subsequent shadow generation. iPAD therefore combines scene-consistent foreground adaptation with explicit physical shadow guidance: foreground harmonization and relighting are performed first, followed by the construction of a coarse shadow prior from reconstructed geometry and estimated illumination, providing consistent guidance for global shadow layout and diffusion-based appearance refinement.
\begin{table}[t]
\centering
\caption{Comparison with representative compositing methods.
``App. Harm.'' denotes foreground appearance harmonization,
``FG Reshading'' denotes foreground reshading, and
``Cast Shadow'' denotes cast-shadow generation.
SA denotes SIGGRAPH Asia.}
\label{tab:function_comparison}

\vspace{-3pt}
\resizebox{\linewidth}{!}{%
\begin{tabular}{@{}lccc@{}}
\toprule
Method & \shortstack{App.\\Harm.} & \shortstack{FG\\Reshading} & \shortstack{Cast\\Shadow} \\
\midrule
DoveNet (CVPR'20)~\citep{cong2020dovenet}
& \cmark & \xmark & \xmark \\
Intrinsic Harm. (SA'23)~\citep{careagaCompositing}
& \cmark & \cmark & \xmark \\
ShadowGAN (CVM'19)~\citep{zhang2019shadowgan}
& \xmark & \xmark & \cmark \\
SGRNet (AAAI'22)~\citep{hong2022shadow}
& \xmark & \xmark & \cmark \\
ARShadowGAN (CVPR'20)~\citep{liu2020arshadowgan}
& \xmark & \xmark & \cmark \\
SGDiffusion (CVPR'24)~\citep{liu2024shadow} 
& \xmark & \xmark & \cmark \\
GPSDiffusion (CVPR'25)~\citep{zhao2025shadow} 
& \xmark & \xmark & \cmark \\
\midrule
\textbf{iPAD (Ours)}
& \cmark & \cmark & \cmark \\
\bottomrule
\end{tabular}%
}
\vspace{-5pt}
\end{table}
% Recent geometry-aware methods introduce geometric cues to improve shadow plausibility~\cite{zhao2025shadow,hu2025embedding}, but global shadow structure may still be largely resolved through learned generation rather than explicitly determined by physical projection. In contrast, iPAD converts reconstructed geometry and estimated illumination into an explicit coarse shadow hypothesis, anchoring shadow direction, contact relationship, and global layout before generative refinement. This combines the structural reliability of physical reasoning with the appearance flexibility of learned synthesis.
% Recent geometry-aware and physics-grounded methods introduce geometric and illumination cues to improve shadow plausibility~\cite{zhao2025shadow,hu2025embedding}. PAD further integrates explicit physical anchoring with scene-consistent foreground adaptation, constructing a coarse shadow hypothesis from reconstructed geometry and estimated illumination before generative refinement.

% \input{tables/Functional_Comparison}

\begin{figure*}[t]
\centering
\includegraphics[width=\textwidth]{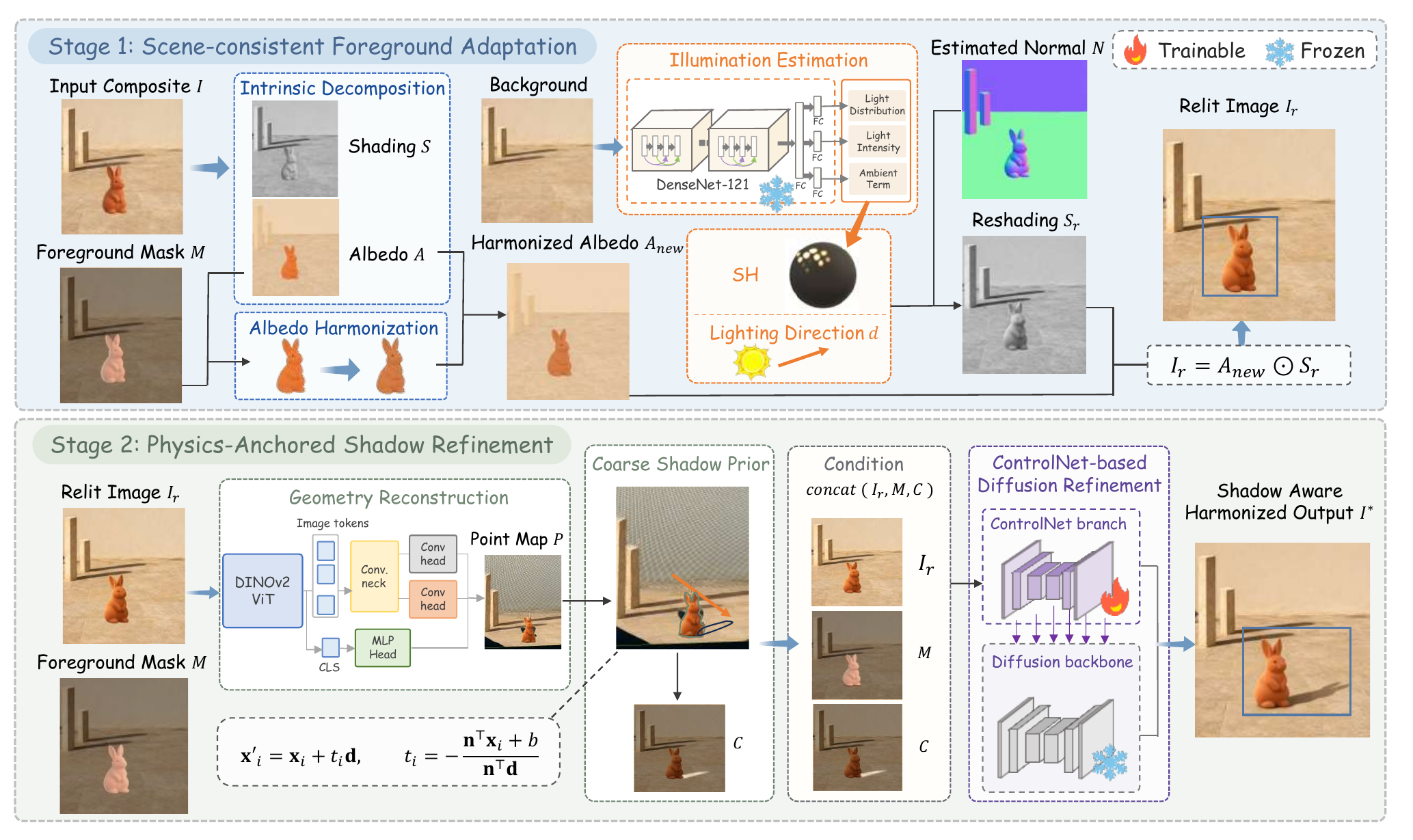}
\caption{Overview of the proposed Intrinsic Harmonization with Physical-Anchor Diffusion (iPAD) framework. The framework first obtains an illumination-consistent representation, constructs a geometry-guided shadow prior, and refines shadows with diffusion.}
\label{fig:pipeline}
\vspace{-10pt}
\end{figure*}
\subsection{Diffusion-Based Synthesis}

Diffusion models have achieved remarkable success in image generation and editing due to their ability to synthesize realistic details and coherent structures~\citep{ho2020denoising,rombach2022high,brooks2023instructpix2pix, wang2025tdedit}. In compositing and harmonization, diffusion-based methods further improve visual naturalness, boundary quality, and fine-detail synthesis~\citep{song2023objectstitch,yu2024cfdiffusion}.

For shadow generation, diffusion models provide strong priors for realistic appearance synthesis but do not inherently guarantee physically plausible global structure~\citep{liu2024shadow}. Recent methods therefore incorporate geometric or physical cues to improve structural controllability~\citep{zhao2025shadow,hu2025embedding}. However, these methods are primarily trained on same-scene foreground–background pairs with largely consistent appearance and illumination cues. Real-world composites often combine foregrounds and backgrounds from different scenes, introducing discrepancies that may interfere with geometry estimation and shadow generation. Even with geometric or physical guidance, the generator may therefore still need to resolve cross-scene ambiguities in global shadow structure and local appearance.
% \input{tables/Functional_Comparison}
% \begin{figure*}[t]
% \centering
% \includegraphics[width=\textwidth]{assets/pipeline.pdf}
% \caption{Overview of the proposed Intrinsic Harmonization with Physical-Anchor Diffusion (iPAD) framework. The framework first obtains an illumination-consistent representation, constructs a geometry-guided shadow prior, and refines shadows with diffusion.}
% \label{fig:pipeline}
% \vspace{-10pt}
% \end{figure*}

In contrast, iPAD adopts a different division of responsibility: geometry and illumination explicitly determine a coarse shadow hypothesis through physical projection, while diffusion focuses on refining soft boundaries and local appearance under this structural anchor. This physically anchored refinement reduces the burden on diffusion to infer global shadow structure while retaining its flexibility for realistic appearance synthesis. As summarized in Table~\ref{tab:function_comparison}, iPAD further connects this shadow refinement with foreground harmonization and illumination-aware reshading in a progressive shadow-aware compositing framework.
\section{Method}

Given a composite image $I\in\mathbb{R}^{H\times W\times3}$ and foreground mask $M\in\{0,1\}^{H\times W}$, our goal is to generate a final composite image $I^*$ with consistent foreground appearance, illumination, and cast shadow. Unlike conventional harmonization methods that mainly adjust foreground appearance, we propose \textbf{Intrinsic Harmonization with Physical-Anchor Diffusion (iPAD)}, a coarse-to-fine framework that jointly models foreground illumination adaptation and shadow formation under scene-consistent constraints, as illustrated in Fig.~\ref{fig:pipeline}.

iPAD consists of two stages: \emph{scene-consistent foreground adaptation} and \emph{physics-anchored shadow refinement}. Given $(I,M)$, the first stage constructs an illumination-consistent representation $I_r$ through intrinsic decomposition, albedo harmonization, normal and illumination estimation, and foreground reshading. The second stage reconstructs scene geometry, estimates the dominant shadow projection direction, and constructs a geometry-guided coarse shadow prior $C$, which anchors the global shadow structure before conditional diffusion refinement. The overall process is formulated as:
\begin{equation}
(I,M)
\rightarrow
(A,S,N,SH,d)
\rightarrow
I_r
\rightarrow
P
\rightarrow
C
\rightarrow
I^* .
\end{equation}

Here, $A$ and $S$ denote albedo and shading, $N$ is the estimated surface-normal map, $SH$ represents environment illumination using spherical harmonics, and $d\in\mathbb{R}^{3}$ is the normalized dominant shadow-projection direction derived from $SH$. $I_r$ denotes the harmonized and relit intermediate image, $P$ is the dense point map reconstructed from $I_r$, and $C$ is the geometry-guided coarse shadow prior. Finally, the diffusion model generates $I^*$ conditioned on $(I_r,M,C)$, where geometry and illumination constrain global shadow structure while diffusion refines local shadow appearance.

% \noindent\textbf{Remark.}
% As illustrated in Fig.~\ref{fig:challenge}, direct shadow prediction is ill-posed because image appearance alone cannot uniquely determine scene illumination and geometry. Moreover, shadow structure and local appearance details require different inductive biases. PAD therefore adopts a coarse-to-fine strategy that first aligns foreground illumination, then anchors shadow structure through physical constraints, and finally refines local appearance using diffusion.

% \noindent\textbf{Overview.}
% Fig.~\ref{fig:pipeline} illustrates the overall architecture of PAD. Given a composite image and foreground mask, PAD first constructs an illumination-consistent representation $I_r$ through intrinsic decomposition, albedo harmonization, and spherical harmonic-based foreground reshading. It then reconstructs scene geometry and estimates the dominant shadow direction to build a geometry-guided coarse shadow prior $C$. Finally, a conditional diffusion model generates the shadow-aware composite image $I^*$ from $(I_r,M,C)$, where geometry and illumination constrain global shadow structure while diffusion refines local appearance details.

\subsection{Scene-consistent Foreground Adaptation}
\label{sec:hr}

The first stage constructs an illumination-consistent representation by reducing foreground-background appearance and illumination mismatch.

\noindent\textbf{Intrinsic Decomposition.}
Given the composite image $I$, we use a pretrained intrinsic decomposition model~\citep{careagaCompositing} to decompose it into albedo and shading:
\begin{equation}
I=A\odot S,
\end{equation}
where $A$ and $S$ denote the albedo and shading components, respectively. The decomposition is performed in linear RGB space to provide a physically meaningful representation for subsequent albedo harmonization and foreground reshading.

\noindent\textbf{Albedo Harmonization.}
A pretrained albedo harmonization model~\citep{careagaCompositing} is applied to the foreground albedo to reduce reflectance inconsistency between the inserted object and target scene. The resulting harmonized albedo is denoted as $A_{\mathrm{new}}$, while the background region remains unchanged.

\noindent\textbf{Normal and Illumination Estimation.}
We construct the surface-normal representation using complementary geometry cues from pretrained MoGe-2~\citep{wang2026moge} and Omnidata~\citep{eftekhar2021omnidata}, where MoGe-2 provides foreground geometry cues and Omnidata provides surface-normal estimates for the surrounding background, yielding the normal map $N$ for foreground reshading. Meanwhile, environment illumination is estimated from the background region $(1-M)\odot I$ using EMLight~\citep{zhan2021emlight} and represented by spherical harmonic coefficients $SH$.

\noindent\textbf{Foreground Reshading.}
Given the estimated normal map $N$ and illumination coefficients $SH$, foreground shading is reconstructed through spherical harmonic rendering:
\begin{equation}
S_r=(1-M)\odot S+M\odot R(N,SH),
\end{equation}
where $R(\cdot)$ denotes the spherical harmonic rendering function. This preserves the original background shading while reconstructing the foreground shading under the estimated scene illumination.

The illumination-consistent intermediate image is obtained as:
\begin{equation}
I_r=A_{\mathrm{new}}\odot S_r,
\end{equation}
where $I_r$ preserves foreground reflectance while aligning its appearance and shading with the target illumination.

\subsection{Physics-Anchored Shadow Refinement}
\label{sec:pdsr}

Given the illumination-consistent intermediate image $I_r$, iPAD generates physically plausible shadows through geometry-guided prior construction and conditional diffusion refinement.

\noindent\textbf{Dominant Shadow Projection Direction.}
EMLight~\citep{zhan2021emlight} represents scene illumination as directional samples on the sphere together with corresponding intensity and ambient components. To obtain a single direction for geometric shadow projection, we evaluate the directional illumination samples and select the direction with the highest non-ambient illumination energy as the dominant incident-light direction. This direction is reversed to obtain the shadow projection direction, transformed into the coordinate convention of the geometry module, and normalized as $d\in\mathbb{R}^{3}$. In our formulation, $d$ points from the occluder toward potential shadow receivers and is used only for coarse shadow construction.

\noindent\textbf{Geometry Reconstruction.}
The pretrained MoGe-2 model~\citep{wang2026moge} is applied to $I_r$ to obtain a dense point representation $P\in\mathbb{R}^{H\times W\times3}$, where each pixel corresponds to a 3D scene point. This representation provides the geometric basis for identifying potential shadow receivers under the estimated projection direction.

\noindent\textbf{Coarse Shadow Prior.}
Given the foreground mask $M$ and point map $P$, we extract the largest external foreground contour, sample contour points, and lift them into 3D using their corresponding points in $P$, obtaining a compact geometric representation of the occluder.

We then construct local receiver hypotheses from background points surrounding the foreground. Specifically, nearby background points are partitioned into lower and upper/side regions relative to the bottom of the foreground, yielding floor-like and wall-like receiver candidates. A local plane is fitted to the corresponding 3D points of each candidate using SVD. These planes serve as local geometric approximations rather than semantic floor or wall predictions.

Let $\mathbf{x}_i\in\mathbb{R}^{3}$ denote the $i$-th sampled 3D contour point. For a receiver plane with unit normal $\mathbf{n}$ and offset $b$, the shadow projection is:
\begin{equation}
\mathbf{x}'_i=\mathbf{x}_i+t_i d,\qquad
t_i=-\frac{\mathbf{n}^{\top}\mathbf{x}_i+b}{\mathbf{n}^{\top}d}.
\end{equation}

Only intersections satisfying $t_i>0$ are retained, while degenerate near-parallel ray-plane configurations are discarded. The projected contour is then mapped back to the image plane using the projection associated with $P$.

To compensate for residual geometric inconsistencies, we first apply a lightweight contact correction to the projected contour and then estimate a RANSAC-based 2D affine deformation from the original contour to the projected contour, which is applied to the foreground mask. This preserves object-dependent shadow shape while following the geometry and illumination constraints defined by $P$ and $d$.

Applying this procedure to the floor and wall planes produces two candidate masks $C_{\mathrm f}$ and $C_{\mathrm w}$, which are fused as:
\begin{equation}
C=(1-M)\odot\max(C_{\mathrm f},C_{\mathrm w}).
\end{equation}

The resulting prior $C$ provides structural guidance for shadow direction, contact relationship, and global spatial layout, while diffusion refines boundary transitions and local appearance. Detailed implementation settings are provided in the Appendix.

% \noindent\textbf{Conditional Diffusion Refinement.}
% % Following SGDiffusion~\cite{liu2024shadow}, the illumination-consistent image $I_r$, foreground mask $M$, and coarse shadow prior $C$ are used as conditions to generate the final shadow-aware composite image $I^\*$.
% Following SGDiffusion~\cite{liu2024shadow}, we adopt a ControlNet-based conditional diffusion architecture~\cite{zhang2023adding}, where the illumination-consistent image $I_r$, foreground mask $M$, and coarse shadow prior $C$ are used as conditions to generate the final shadow-aware composite image $I^\*$.

% We follow the standard SGDiffusion denoising objective:
% \begin{equation}
% \mathcal{L}_{\mathrm{diff}}
% =
% \mathbb{E}_{x_0,\epsilon,t}
% \left[
% \left\|
% \epsilon-
% \epsilon_{\theta}(x_t,t;I_r,M,C)
% \right\|_2^2
% \right],
% \end{equation}
% where $x_0$ denotes the ground-truth shadow-aware composite image and $x_t$ is its noisy version at timestep $t$.

% Following SGDiffusion~\cite{liu2024shadow}, an auxiliary binary cross-entropy loss $\mathcal{L}_{\mathrm{aux}}$ is introduced for shadow localization supervision:
% \begin{equation}
% \mathcal{L}
% =
% \mathcal{L}_{\mathrm{diff}}
% +
% \lambda_{\mathrm{aux}}\mathcal{L}_{\mathrm{aux}},
% \end{equation}
% % where $\lambda_{\mathrm{aux}}$ balances the diffusion objective and auxiliary shadow supervision.
% where $\lambda_{\mathrm{aux}}=0.1$ balances the diffusion objective and auxiliary shadow supervision.
\paragraph{Conditional Diffusion Refinement.}
Following SGDiffusion~\citep{liu2024shadow}, we adopt a ControlNet-based conditional diffusion architecture~\citep{zhang2023adding}, where the illumination-consistent image $I_r$, foreground mask $M$, and coarse shadow prior $C$ are used as conditions to generate the final shadow-aware composite image $I^*$.

We follow the standard SGDiffusion denoising objective:
\begin{equation}
\mathcal{L}_{\mathrm{diff}}
=
\mathbb{E}_{x_0,\epsilon,t}
\left[
\left\|
\epsilon -
\epsilon_{\theta}(x_t,t;I_r,M,C)
\right\|_2^2
\right],
\end{equation}
where $x_0$ denotes the ground-truth shadow-aware composite image and $x_t$ is its noisy version at timestep $t$.

Following SGDiffusion~\citep{liu2024shadow}, an auxiliary binary cross-entropy loss $\mathcal{L}_{\mathrm{aux}}$ is introduced for shadow localization supervision:
\begin{equation}
\mathcal{L}
=
\mathcal{L}_{\mathrm{diff}}
+
\lambda_{\mathrm{aux}}\mathcal{L}_{\mathrm{aux}},
\end{equation}
where $\lambda_{\mathrm{aux}}=0.1$ balances the diffusion objective and auxiliary shadow supervision.
\begin{figure*}[t]
\centering

% Fixed size for all images
\newcommand{\qualimg}[1]{%
    \includegraphics[
        width=0.188\textwidth,
        height=2.4cm
    ]{#1}%
}

\vspace{0.5mm}

% ---------- Row 1: Cup ----------
\makebox[\textwidth][c]{%
    \includegraphics[width=0.188\textwidth,height=2.4cm]{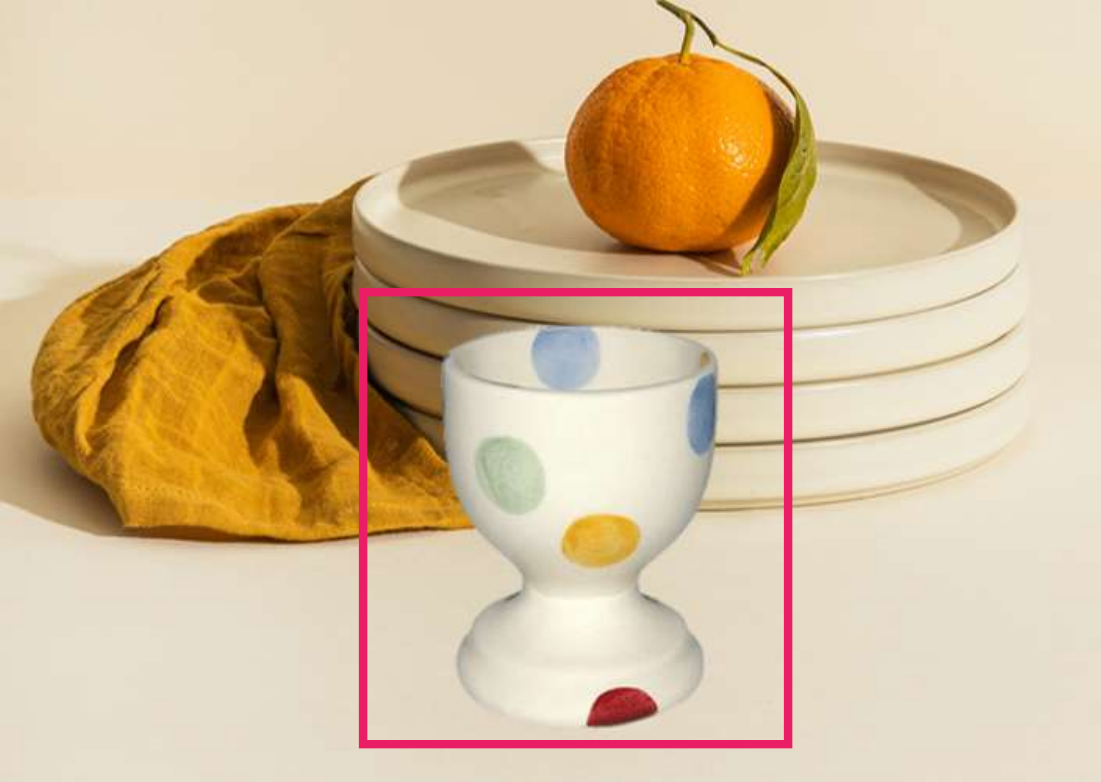}%
    \hspace{0.008\textwidth}%
    \includegraphics[width=0.188\textwidth,height=2.4cm]{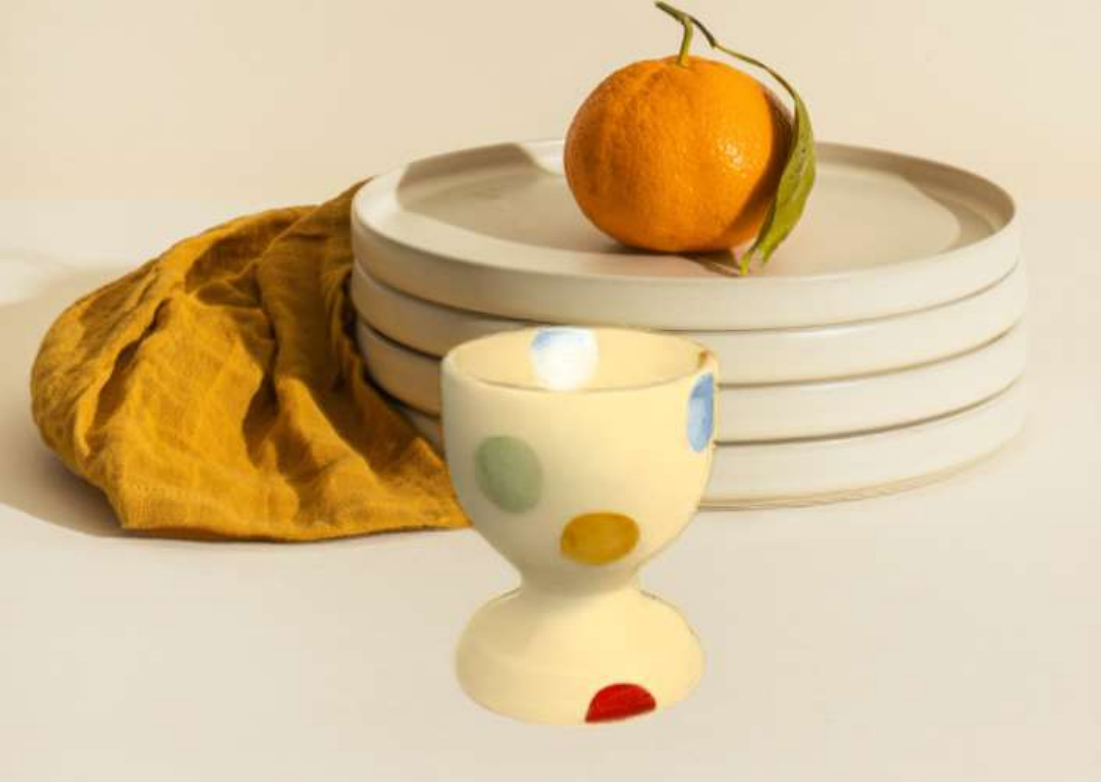}%
    \hspace{0.008\textwidth}%
    \includegraphics[width=0.188\textwidth,height=2.4cm]{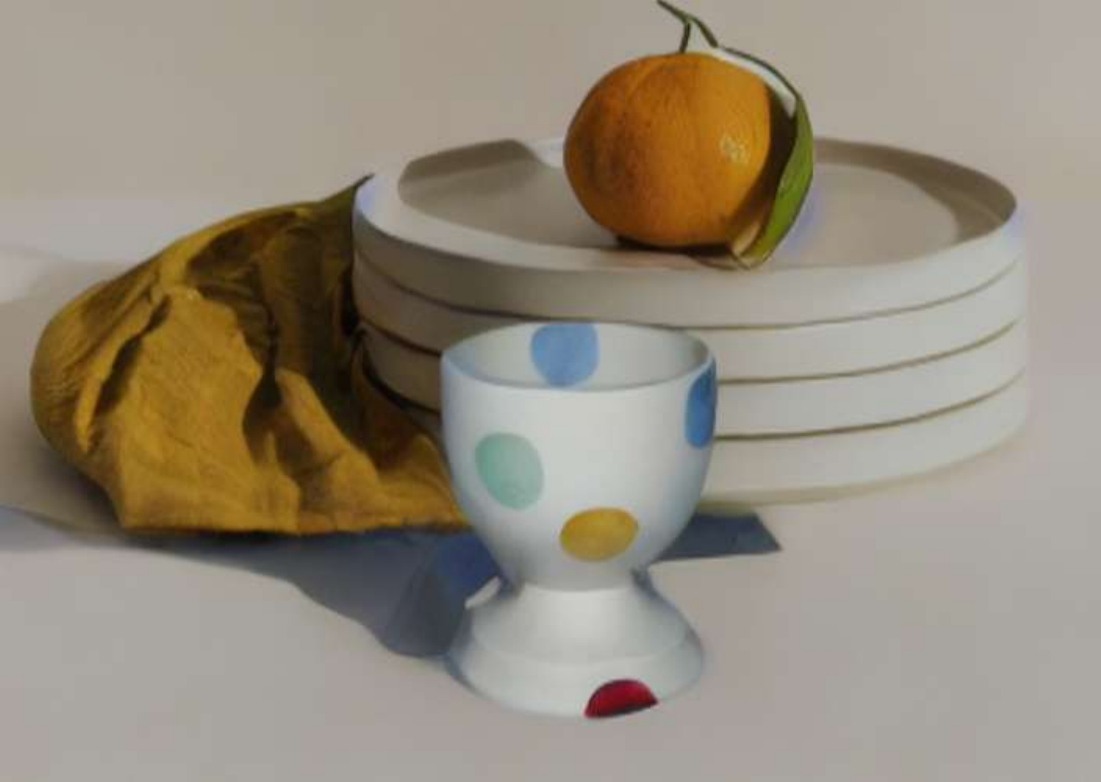}%
    \hspace{0.008\textwidth}%
    \includegraphics[width=0.188\textwidth,height=2.4cm]{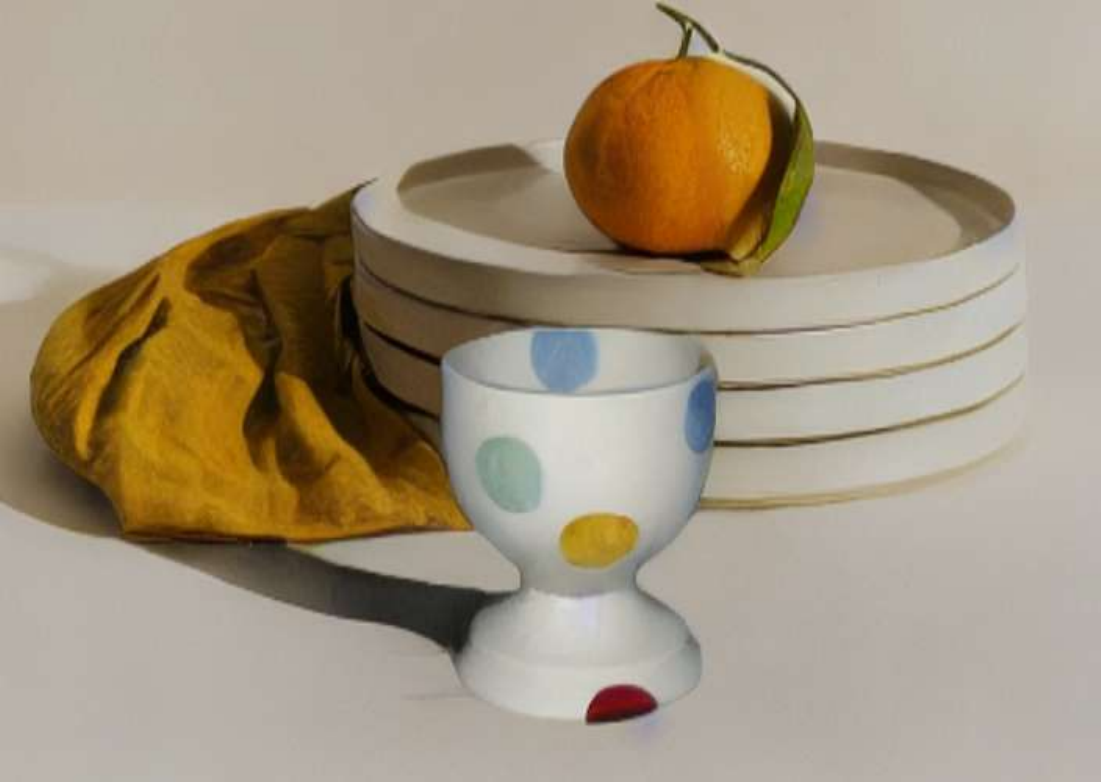}%
    \hspace{0.008\textwidth}%
    \includegraphics[width=0.188\textwidth,height=2.4cm]{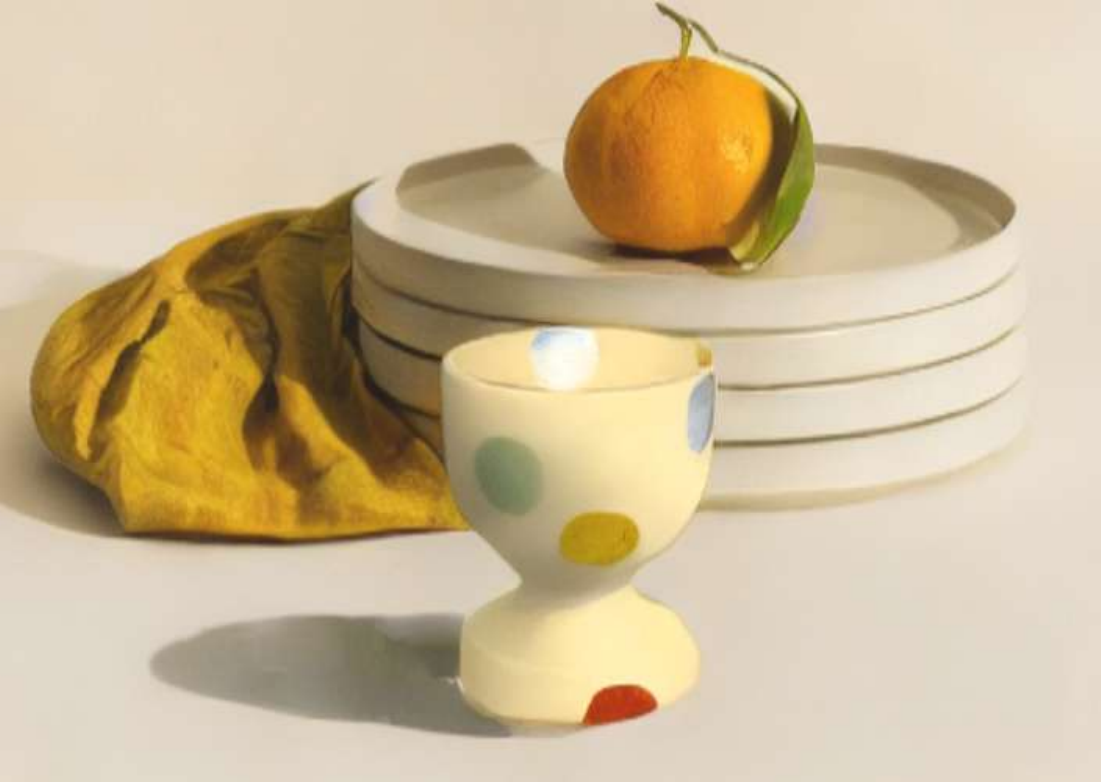}%
}

\vspace{0.8mm}

% ---------- Row 2: Dog ----------
\makebox[\textwidth][c]{%
    \includegraphics[width=0.188\textwidth,height=2.4cm]{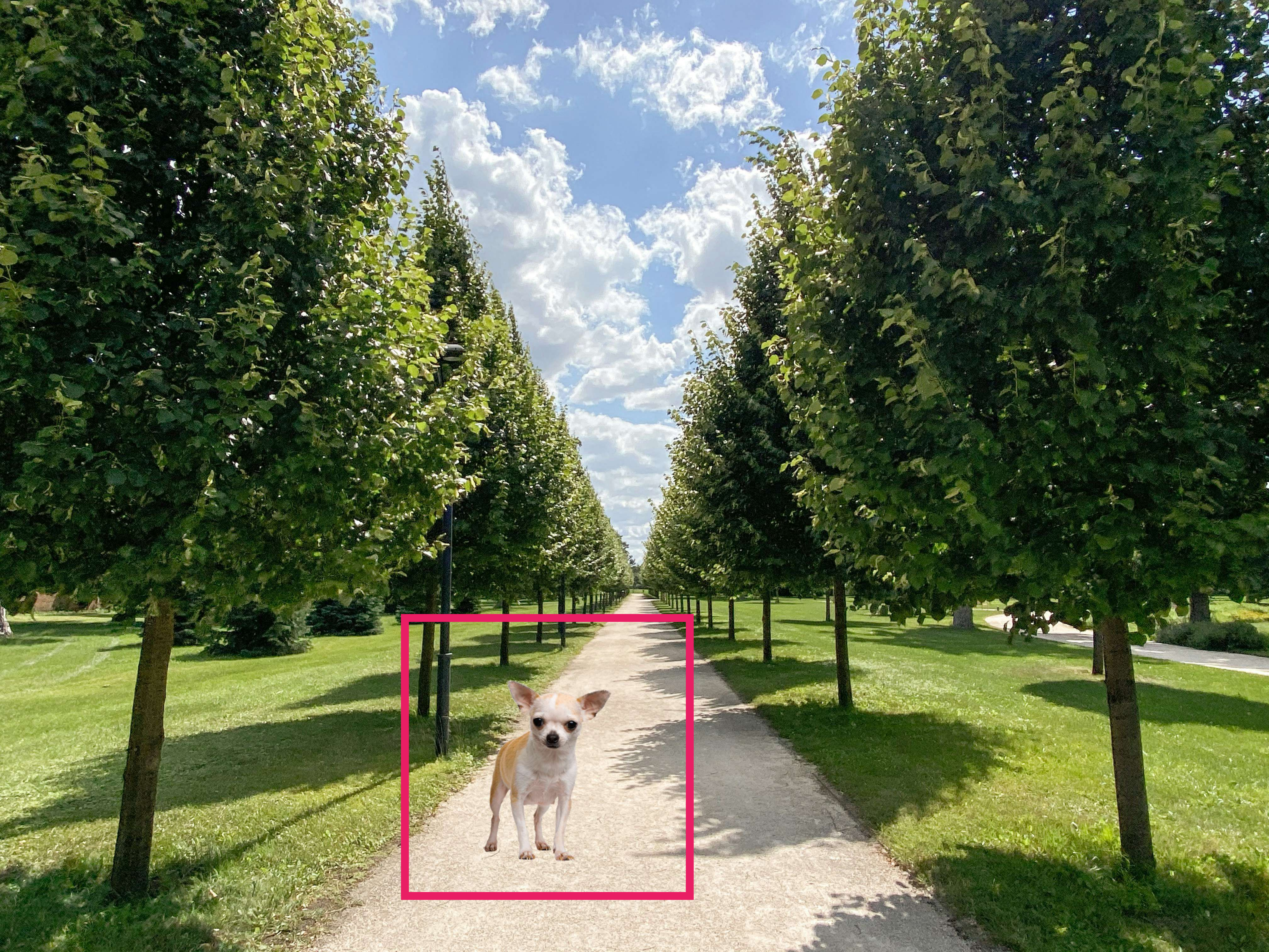}%
    \hspace{0.008\textwidth}%
    \includegraphics[width=0.188\textwidth,height=2.4cm]{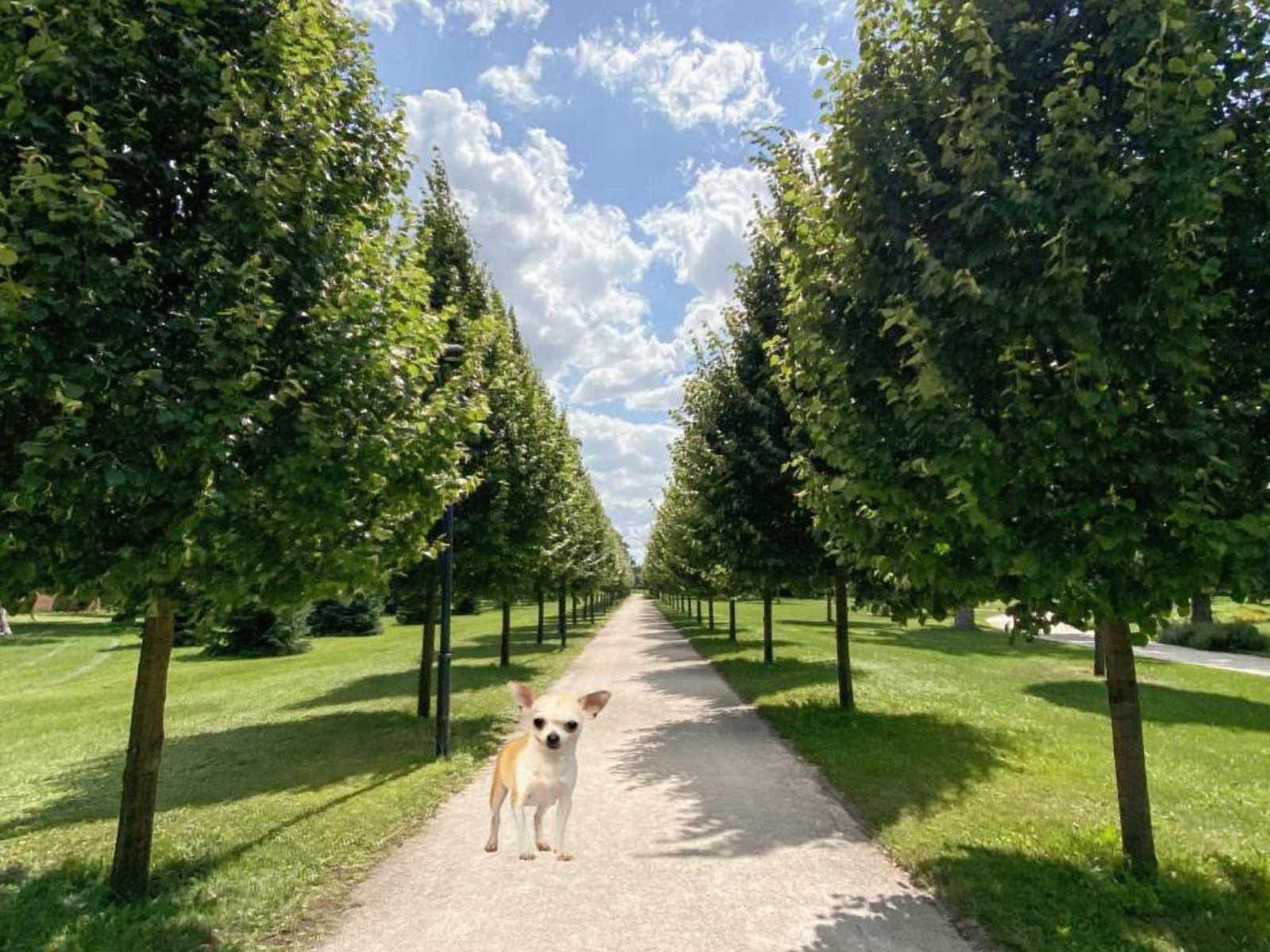}%
    \hspace{0.008\textwidth}%
    \includegraphics[width=0.188\textwidth,height=2.4cm]{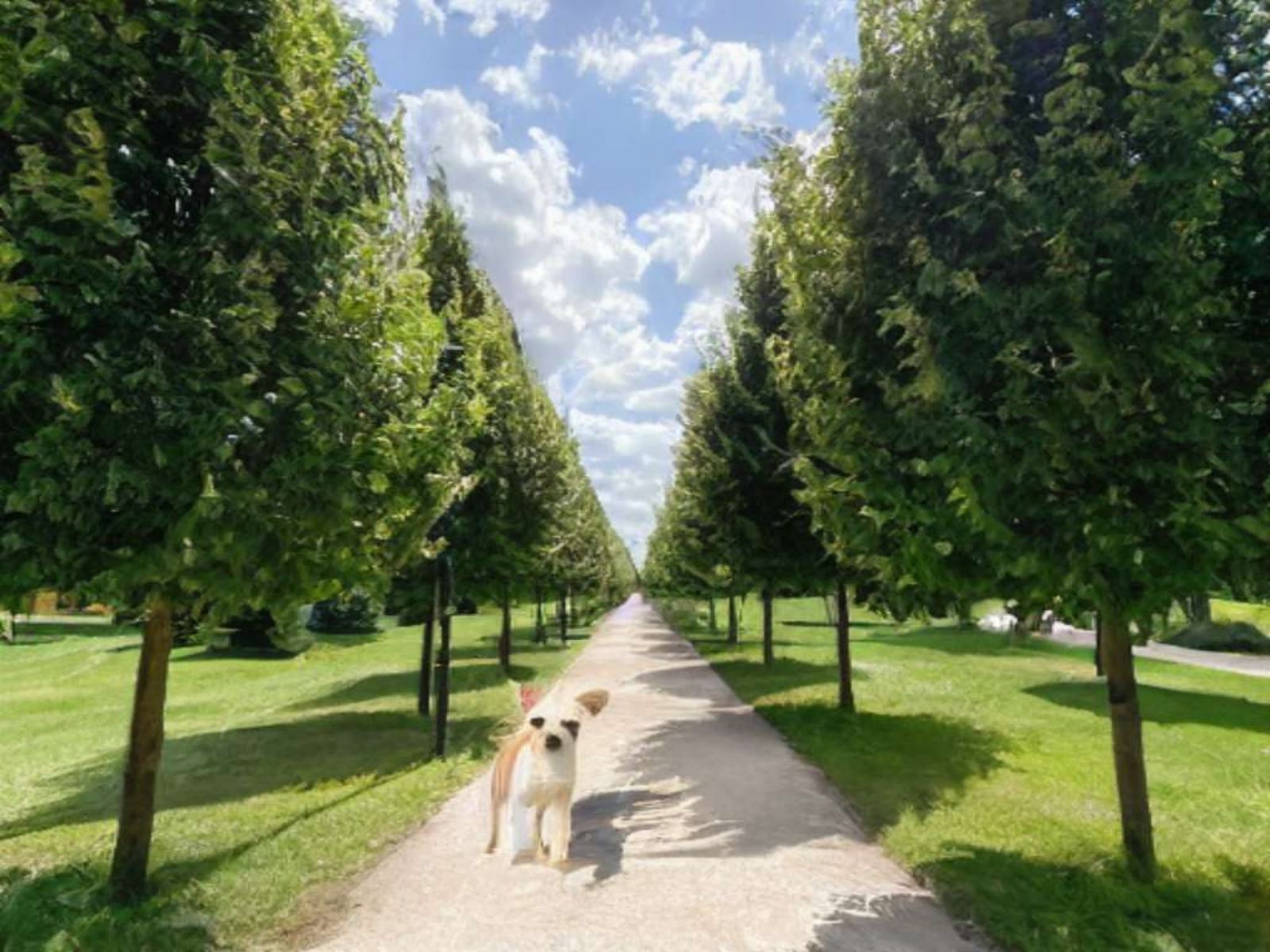}%
    \hspace{0.008\textwidth}%
    \includegraphics[width=0.188\textwidth,height=2.4cm]{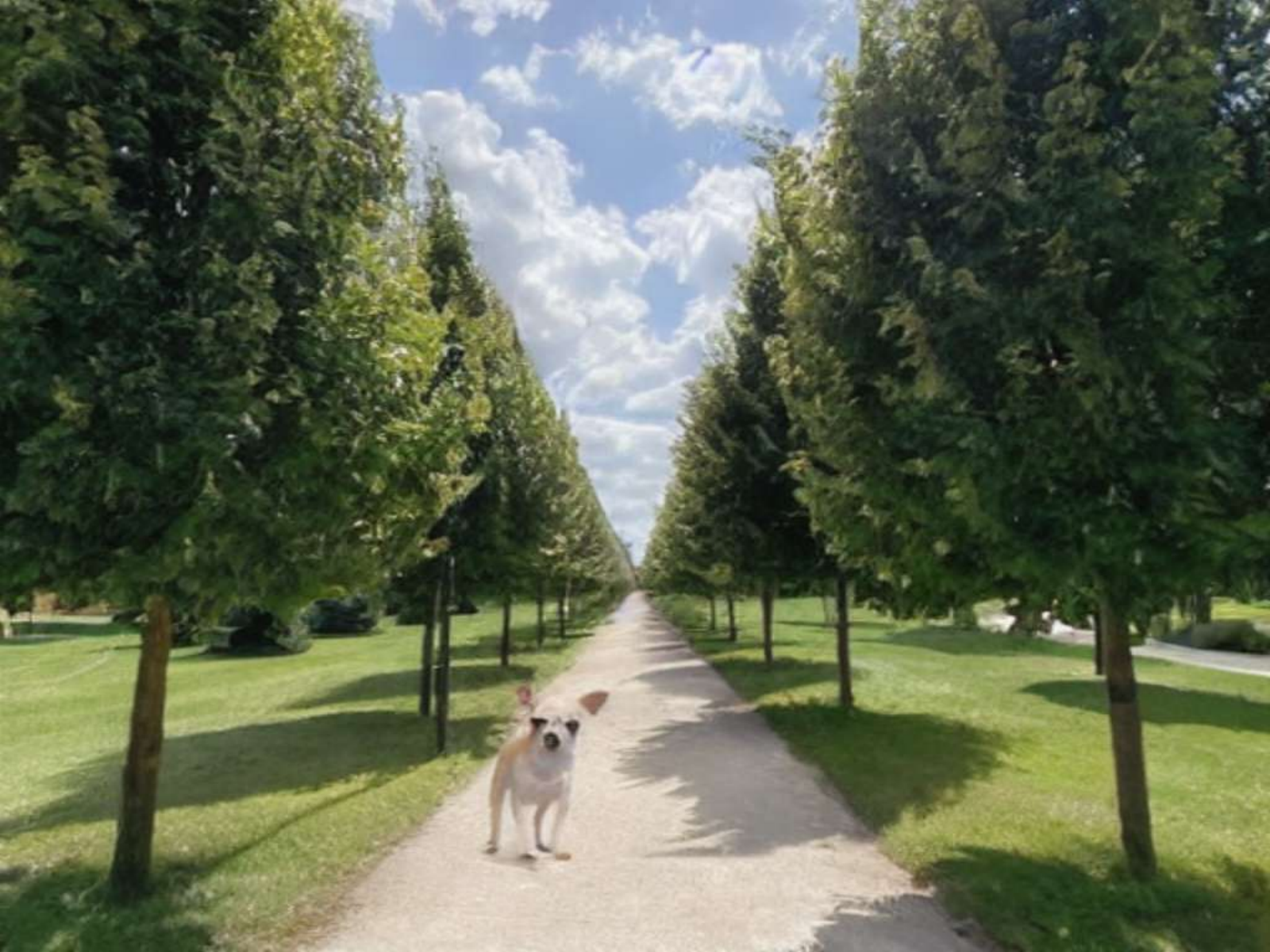}%
    \hspace{0.008\textwidth}%
    \includegraphics[width=0.188\textwidth,height=2.4cm]{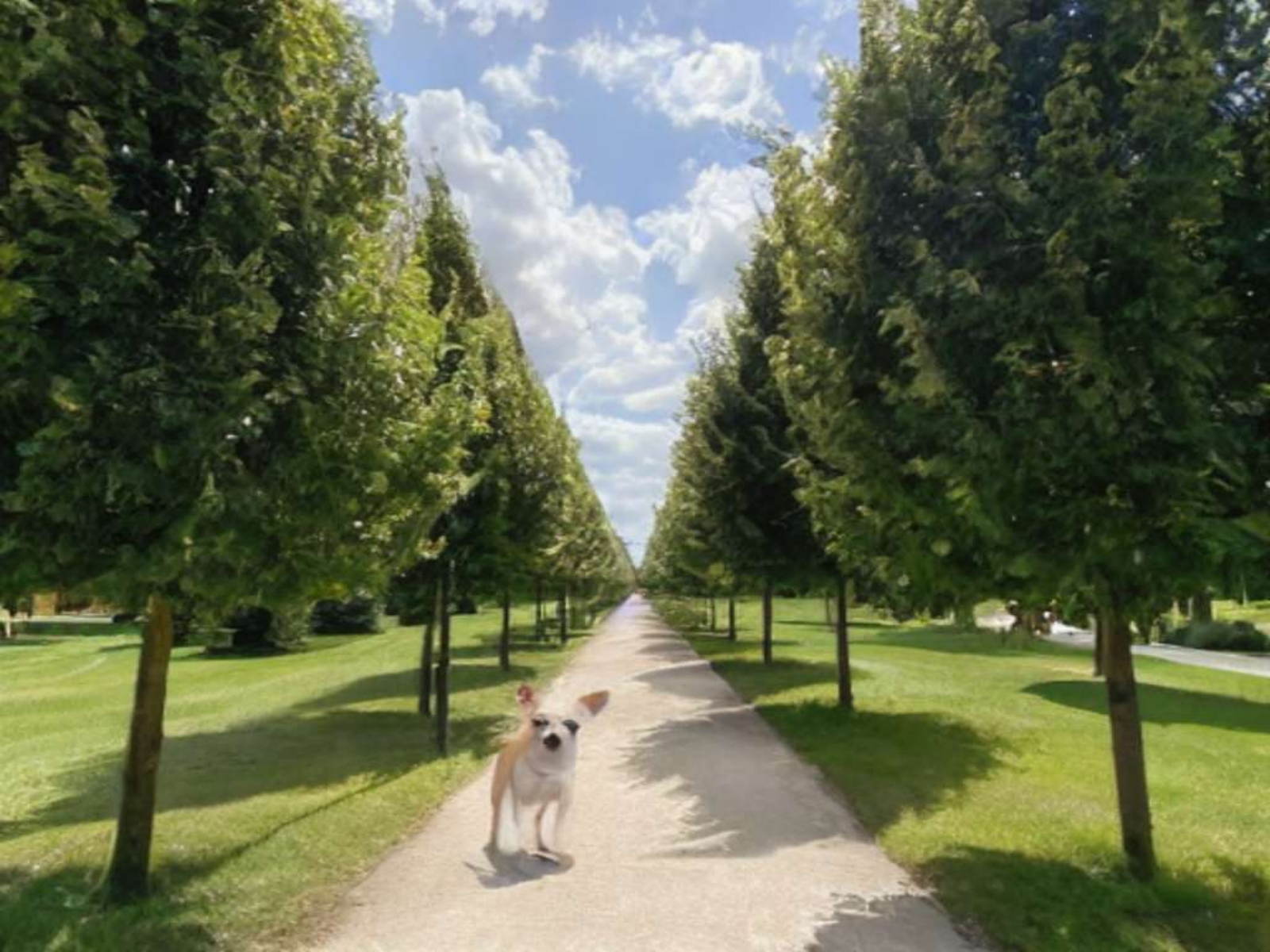}%
}

\vspace{0.8mm}

% ---------- Row 3: Duck ----------
\makebox[\textwidth][c]{%
    \includegraphics[width=0.188\textwidth,height=2.4cm]{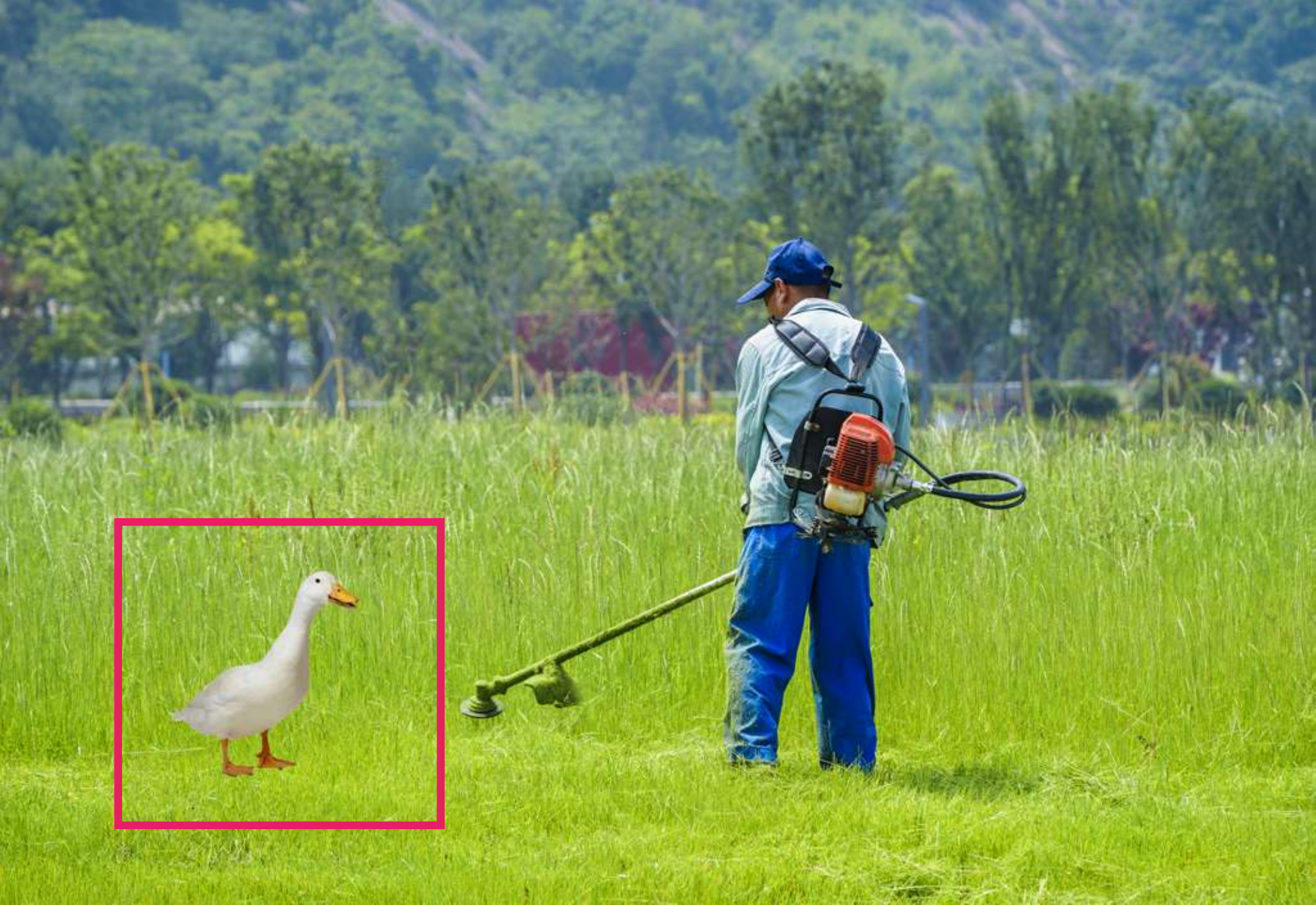}%
    \hspace{0.008\textwidth}%
    \includegraphics[width=0.188\textwidth,height=2.4cm]{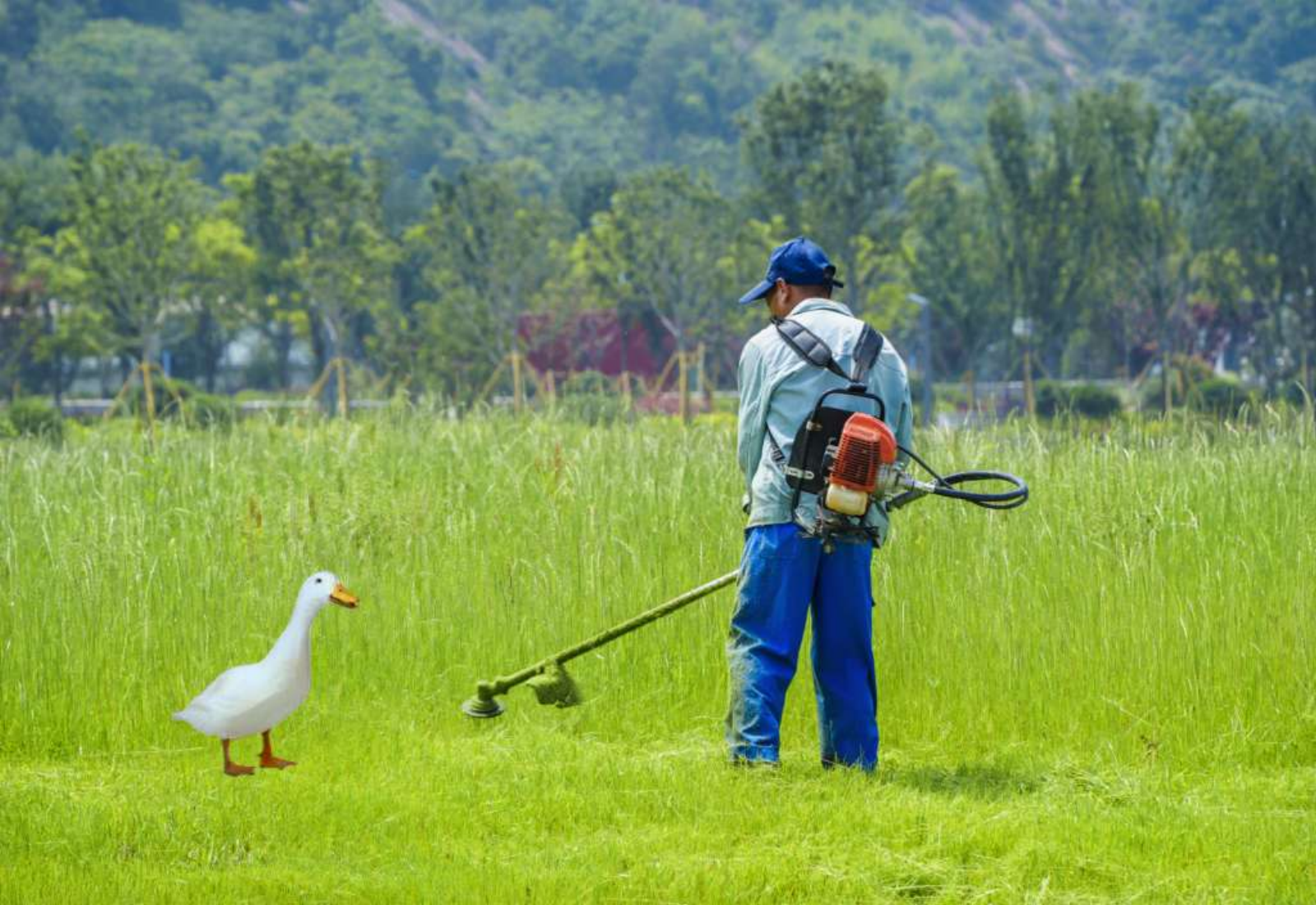}%
    \hspace{0.008\textwidth}%
    \includegraphics[width=0.188\textwidth,height=2.4cm]{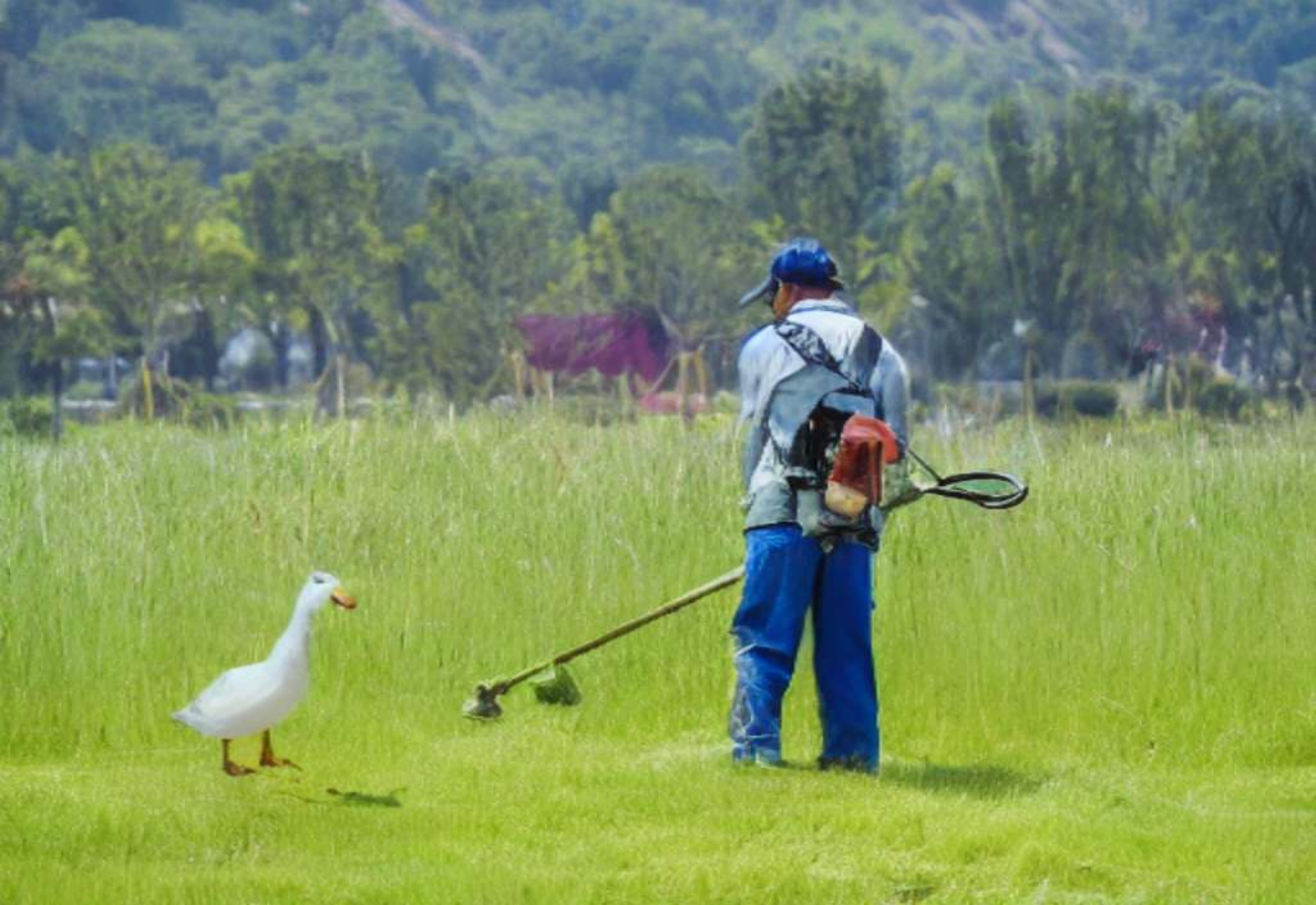}%
    \hspace{0.008\textwidth}%
    \includegraphics[width=0.188\textwidth,height=2.4cm]{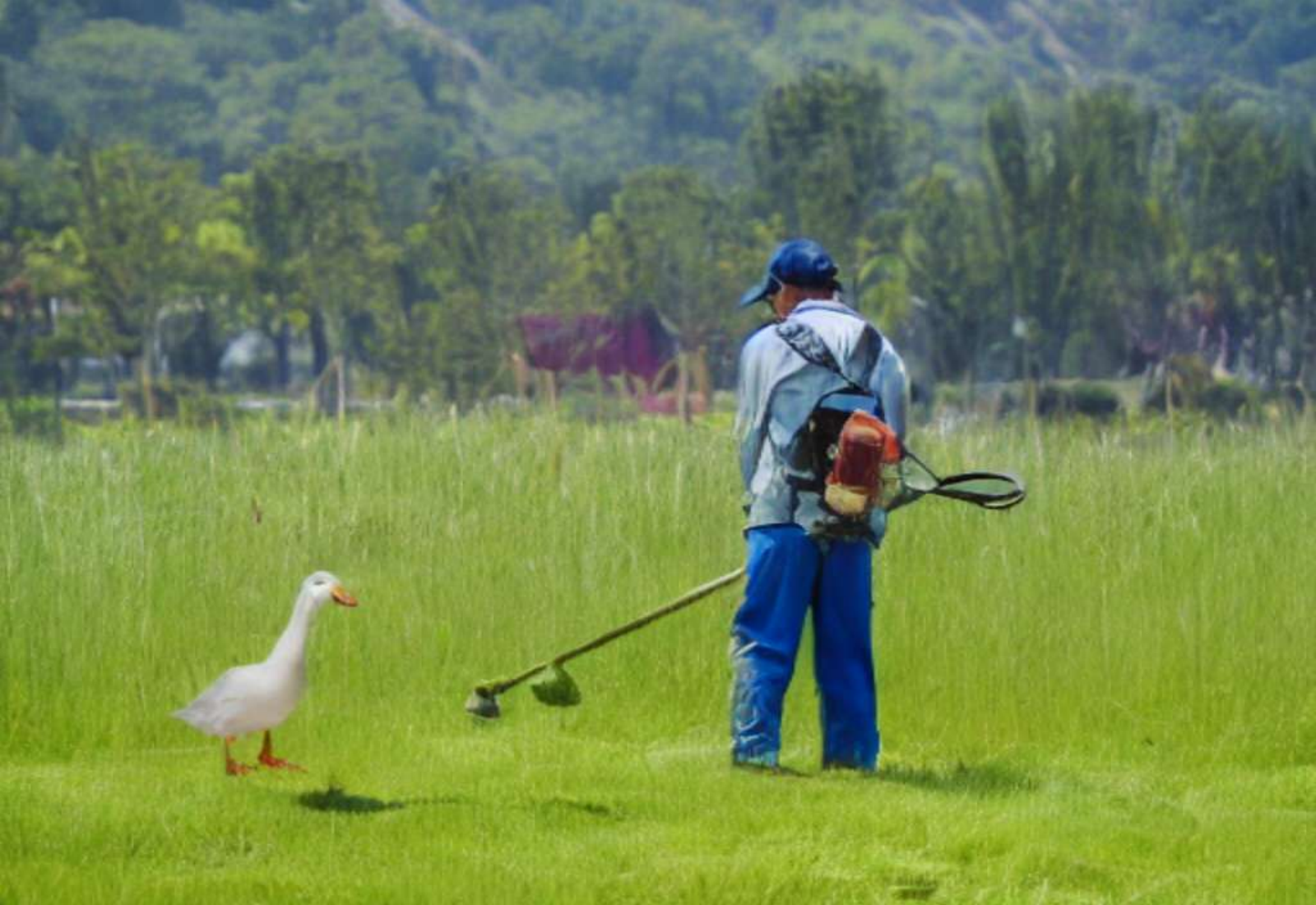}%
    \hspace{0.008\textwidth}%
    \includegraphics[width=0.188\textwidth,height=2.4cm]{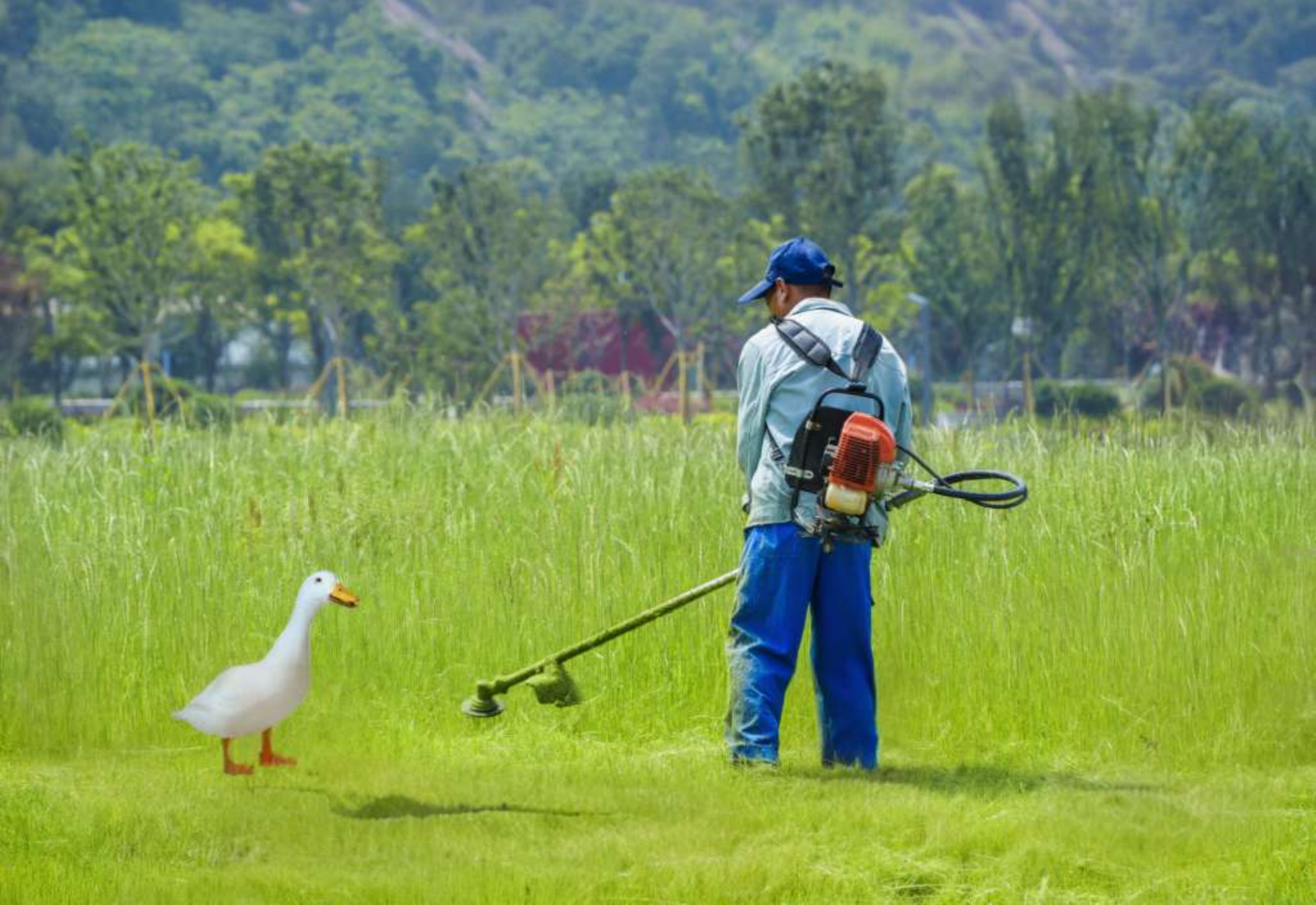}%
}

\vspace{-0.5mm}

% ---------- Column labels ----------
\makebox[\textwidth][c]{%
    \parbox{0.188\textwidth}{\centering\scriptsize\textbf{Input}}%
    \hspace{0.008\textwidth}%
    \parbox{0.188\textwidth}{\centering\scriptsize\textbf{IHIC}}%
    \hspace{0.008\textwidth}%
    \parbox{0.188\textwidth}{\centering\scriptsize\textbf{SGDiffusion}}%
    \hspace{0.008\textwidth}%
    \parbox{0.188\textwidth}{\centering\scriptsize\textbf{GPSDiffusion}}%
    \hspace{0.008\textwidth}%
    \parbox{0.188\textwidth}{\centering\scriptsize\textbf{Ours}}%
}
\vspace{-5mm}
\caption{
Qualitative comparisons. Each row corresponds to a different scene, and each column results show the different methods.
}

\label{fig:qualitative_comparison}
\end{figure*}
\section{Experiments}
\begin{table*}[t]
\centering
\caption{Quantitative comparison with state-of-the-art methods on the DESOBAv2 benchmark. Results are reported on the BOS and BOS-free test subsets. Results of previous methods are taken from GPSDiffusion~\citep{zhao2025shadow}, which uses five generated samples with oracle selection, while iPAD reports results from a single sampling output.}
\vspace{-3mm}
\setlength{\tabcolsep}{2.2pt}

\resizebox{\textwidth}{!}{%
\begin{tabular}{@{}lcccccccccccc@{}}
\toprule
\multirow{2}{*}{Method}
& \multicolumn{6}{c}{BOS Test Images}
& \multicolumn{6}{c}{BOS-Free Test Images} \\
\cmidrule(lr){2-7}
\cmidrule(lr){8-13}
& GRMSE $\downarrow$
& LRMSE $\downarrow$
& GSSIM $\uparrow$
& LSSIM $\uparrow$
& GBER $\downarrow$
& LBER $\downarrow$
& GRMSE $\downarrow$
& LRMSE $\downarrow$
& GSSIM $\uparrow$
& LSSIM $\uparrow$
& GBER $\downarrow$
& LBER $\downarrow$ \\
\midrule

ShadowGAN~\citep{zhang2019shadowgan}
& 7.511 & 67.464 & 0.961 & 0.197 & 0.446 & 0.890
& 17.325 & 76.508 & 0.901 & 0.060 & 0.425 & 0.842 \\

Mask-SG~\citep{hu2019mask}
& 8.997 & 79.418 & 0.951 & 0.180 & 0.500 & 1.000
& 19.338 & 94.327 & 0.906 & 0.044 & 0.500 & 1.000 \\

AR-SG~\citep{liu2020arshadowgan}
& 7.335 & 58.037 & 0.961 & 0.241 & 0.383 & 0.761
& 16.067 & 63.713 & 0.908 & 0.104 & 0.349 & 0.682 \\

SGRNet~\citep{hong2022shadow}
& 7.184 & 68.255 & 0.964 & 0.206 & 0.301 & 0.596
& 15.596 & 60.350 & 0.909 & 0.100 & 0.271 & 0.534 \\

DMASNet~\citep{tao2024shadow}
& 8.256 & 59.380 & 0.961 & 0.228 & 0.276 & 0.547
& 18.725 & 86.694 & 0.913 & 0.055 & 0.297 & 0.574 \\

SGDiffusion~\citep{liu2024shadow}
& 6.098 & 53.611 & \textbf{0.971} & 0.370 & 0.245 & 0.487
& 15.110 & 55.874 & 0.913 & 0.117 & 0.233 & 0.452 \\

GPSDiffusion~\citep{zhao2025shadow}
& 5.896 & 46.713 & 0.966 & 0.374 & 0.213 & 0.423
& \textbf{13.809} & 55.616 & 0.917 & 0.166 & 0.197 & 0.384 \\

% VSDiffusion~\citep{li2026vsdiffusion}
% & 6.422 & 46.542 & 0.964 & 0.377 & \textbf{0.182} & \textbf{0.360}
% & 14.629 & 55.377 & 0.912 & \textbf{0.184} & 0.194 & 0.373 \\

\midrule

\textbf{iPAD (Ours)}
& \textbf{5.803} & \textbf{46.376} & 0.970 & \textbf{0.418}
& \textbf{0.201} & \textbf{0.398}
& 15.031 & \textbf{48.196} & \textbf{0.917}
& \textbf{0.181} & \textbf{0.169} & \textbf{0.319} \\

\bottomrule
\end{tabular}%
}

\label{tab:main_results}
\end{table*}
\subsection{Experimental Settings}

\noindent\textbf{Implementation Details.}  
We implement iPAD in PyTorch and train it on a single NVIDIA RTX 4090 GPU. The diffusion model is initialized from pretrained SGDiffusion weights~\citep{liu2024shadow} and fine-tuned on DESOBAv2 using AdamW with a learning rate of \(1\times10^{-5}\) and a batch size of 1. 

\noindent\textbf{Dataset and Metrics.}  
We quantitatively evaluate all methods on DESOBAv2~\citep{liu2023desobav2} under the standard train/test split. The dataset contains two test subsets: \textbf{BOS}, which contains background object--shadow reference pairs, and \textbf{BOS-free}, which lacks such background references and is therefore more challenging for generalization. Unless otherwise specified, results are reported on both subsets. In addition, we conduct qualitative evaluations on cross-scene compositing examples constructed using foregrounds and backgrounds from different real-world scenes.

We report six standard metrics~\citep{liu2024shadow}: global/local RMSE (GRMSE/LRMSE) for reconstruction error, global/local SSIM (GSSIM/LSSIM) for structural similarity, and global/local BER (GBER/LBER) for binary shadow-mask accuracy. Global metrics are computed over the entire image, while local metrics are computed within the ground-truth shadow region. Lower RMSE and BER and higher SSIM indicate better performance.

\noindent\textbf{Computational Overhead.}
We analyze the inference cost of iPAD on a single NVIDIA RTX 4090 GPU. For a representative image, the full pipeline requires 32.38\,s with a peak memory usage of 21.97\,GB. Diffusion-based shadow refinement is the main bottleneck, requiring 19.11\,s. Therefore, the current implementation is more suitable for offline compositing rather than real-time applications.

\subsection{Evaluation}

\subsubsection{Qualitative Results}

Fig.~\ref{fig:qualitative_comparison} compares representative composite scenes with large foreground--background discrepancies in illumination, color tone, and scene context. 

IHIC mainly improves foreground appearance adaptation but does not explicitly model cast shadows~\citep{careagaCompositing}, resulting in weaker scene interaction. SGDiffusion and GPSDiffusion generate shadows~\citep{liu2024shadow,zhao2025shadow}, but may suffer from inaccurate projection direction, structural artifacts, or insufficient adaptation to scene geometry. In contrast, iPAD benefits from the illumination-consistent relit representation and geometry-guided coarse prior, which jointly provide guidance for shadow layout and appearance refinement.

As shown in Fig.~\ref{fig:qualitative_comparison}, iPAD generates more accurate shadow direction, support region, and contact relationship while achieving smoother boundaries and better foreground--background coherence.
\subsubsection{Quantitative Results}

As shown in Tab.~\ref{tab:main_results}, iPAD achieves the best scores on five of the six metrics on BOS and four of the six metrics on BOS-free, including a tied best GSSIM. On BOS, our method achieves the lowest GRMSE, LRMSE, GBER, and LBER, together with the highest LSSIM. On BOS-free, iPAD reduces LRMSE from 55.616 to 48.196 and LBER from 0.384 to 0.319 compared with GPSDiffusion, corresponding to relative improvements of 13.3\% and 16.9\%, respectively, while obtaining a higher LSSIM and matching its GSSIM. These results demonstrate strong local reconstruction and shadow-mask accuracy, although global reconstruction error remains higher on BOS-free. Notably, iPAD achieves these results with a single generated sample, whereas the compared methods use oracle selection from five samples. Some more recent methods discussed in the related work are not included in the quantitative comparison because their code is not publicly available.

\subsection{Ablation Studies}

% To understand the contribution of each component in iPAD, we analyze three key modules: \textit{(1)} illumination harmonization and reshading, \textit{(2)} geometry-guided coarse shadow prior, and \textit{(3)} diffusion refinement, which respectively improve illumination consistency, global shadow structure, and local appearance.
% To understand the contribution of each component in PAD, we analyze three key modules: \textit{(1)} illumination harmonization and reshading, \textit{(2)} geometry-guided coarse shadow prior, and \textit{(3)} diffusion refinement.

\begin{figure*}[t]
\centering
\setlength{\tabcolsep}{0.8mm}

\begin{tabular}{@{}*{6}{c}@{}}

% ==================== Row 1: Generated Results ====================
\includegraphics[
    width=0.155\textwidth,
    height=3.1cm
]{assets/composite.pdf}
&
\includegraphics[
    width=0.155\textwidth,
    height=3.1cm
]{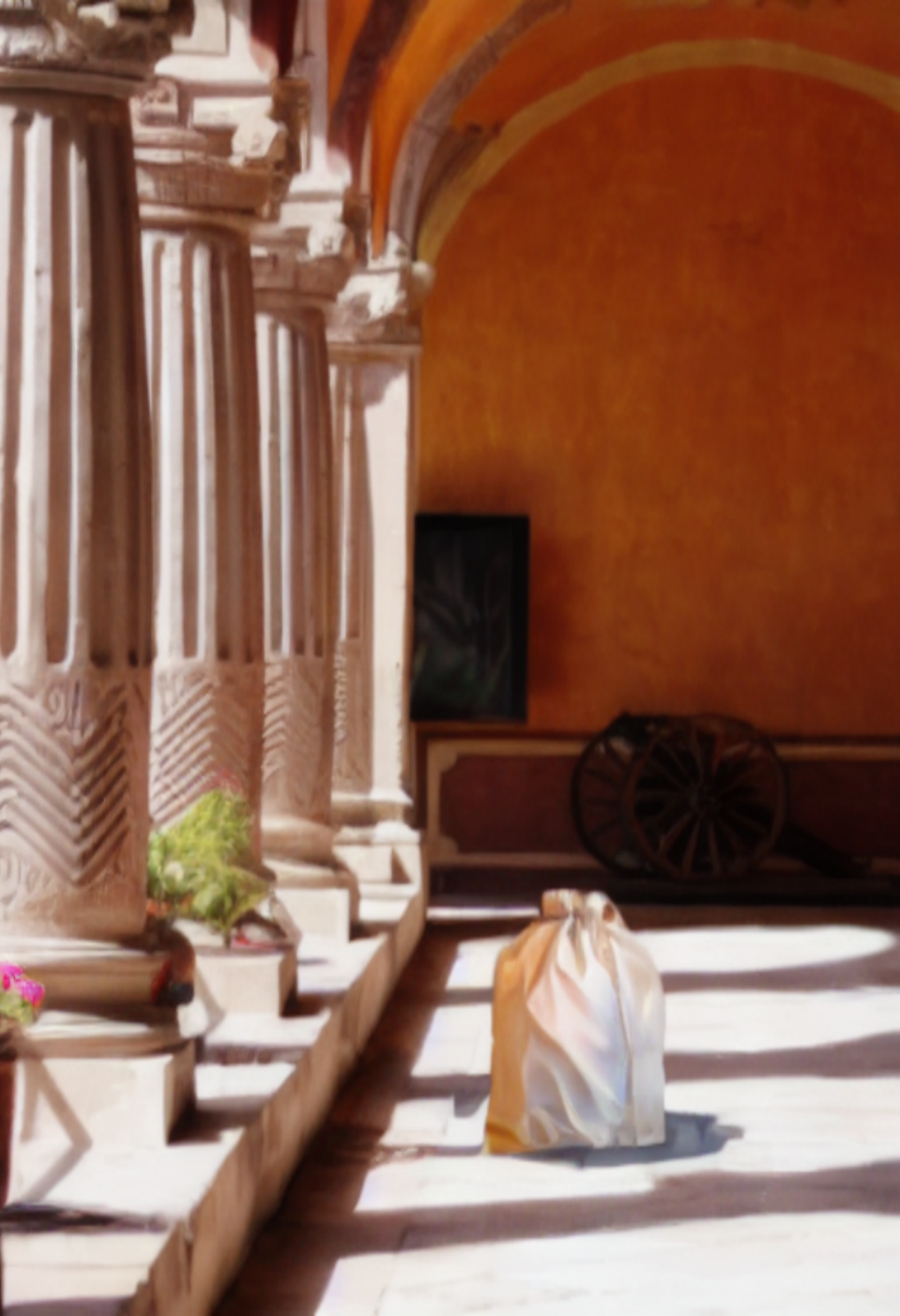}
&
\includegraphics[
    width=0.155\textwidth,
    height=3.1cm
]{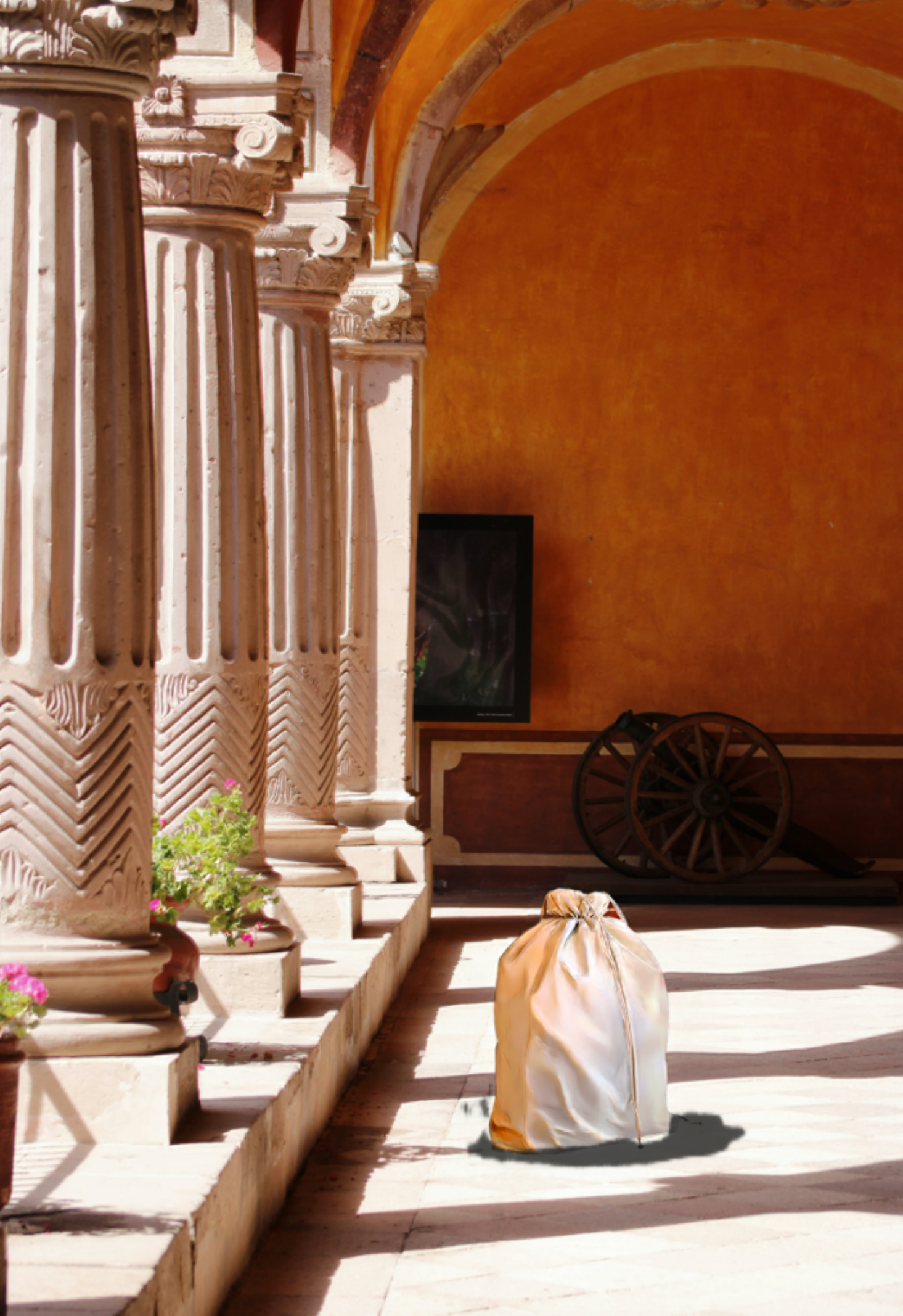}
&
\includegraphics[
    width=0.155\textwidth,
    height=3.1cm
]{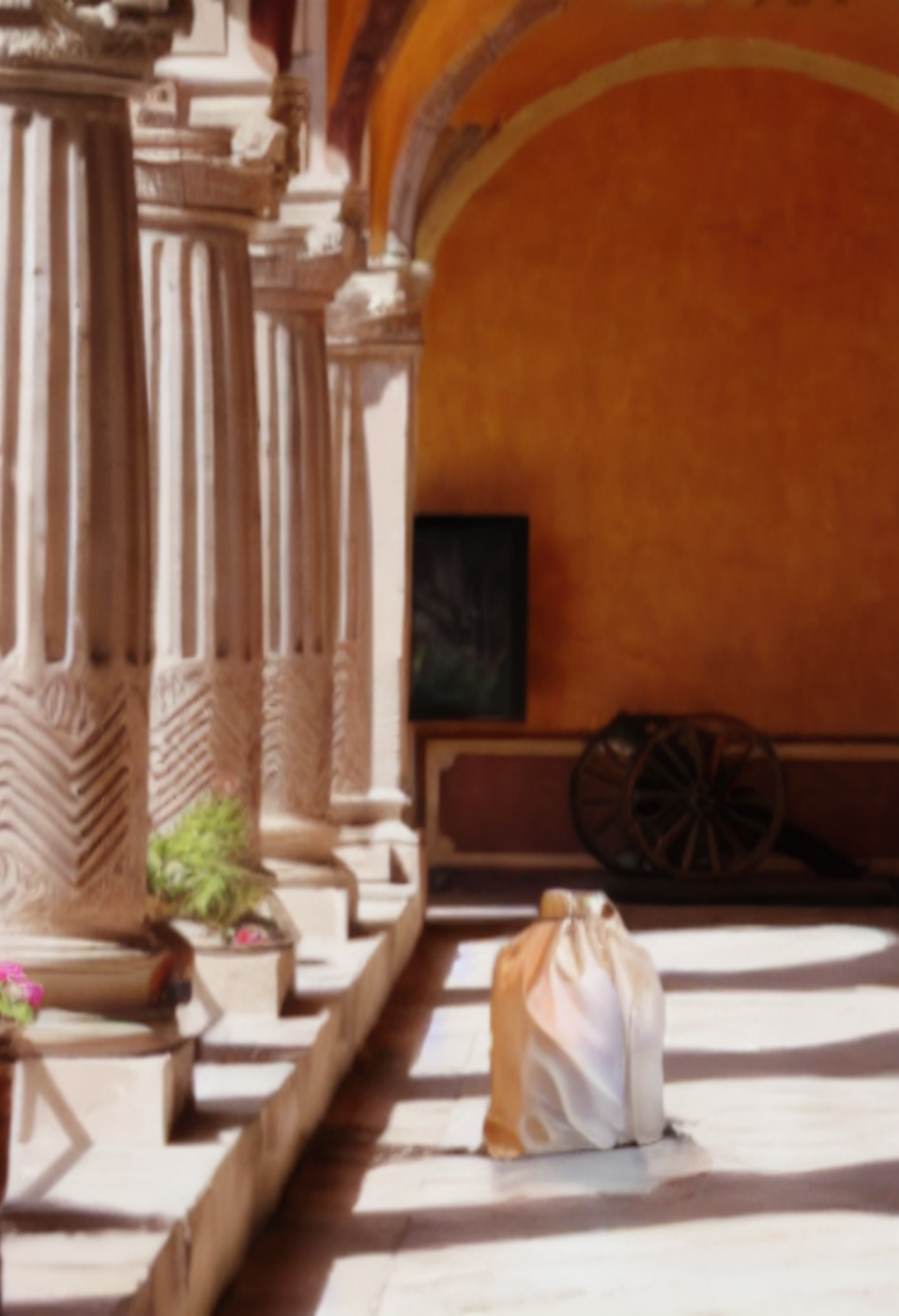}
&
\includegraphics[
    width=0.155\textwidth,
    height=3.1cm
]{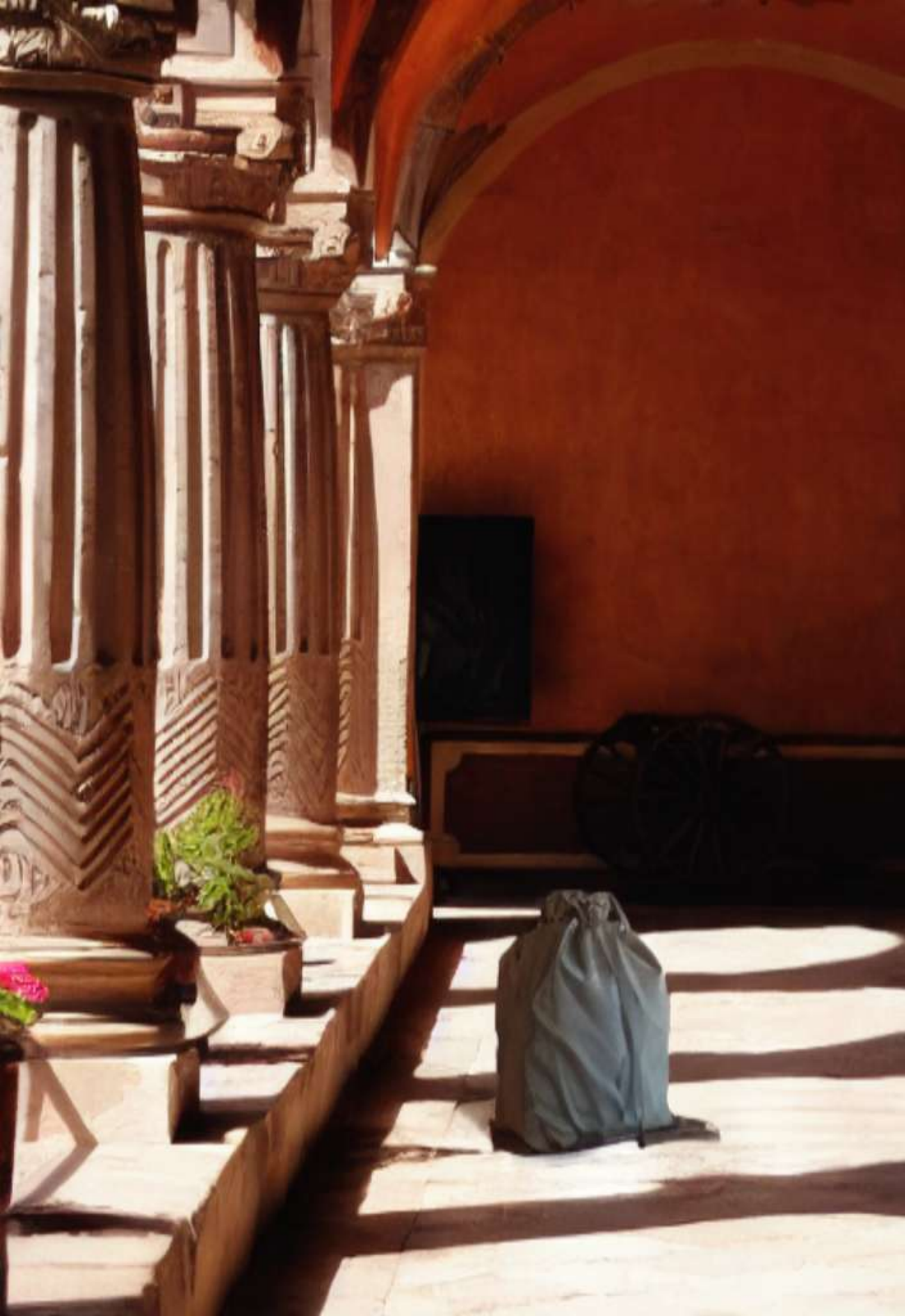}
&
\includegraphics[
    width=0.155\textwidth,
    height=3.1cm
]{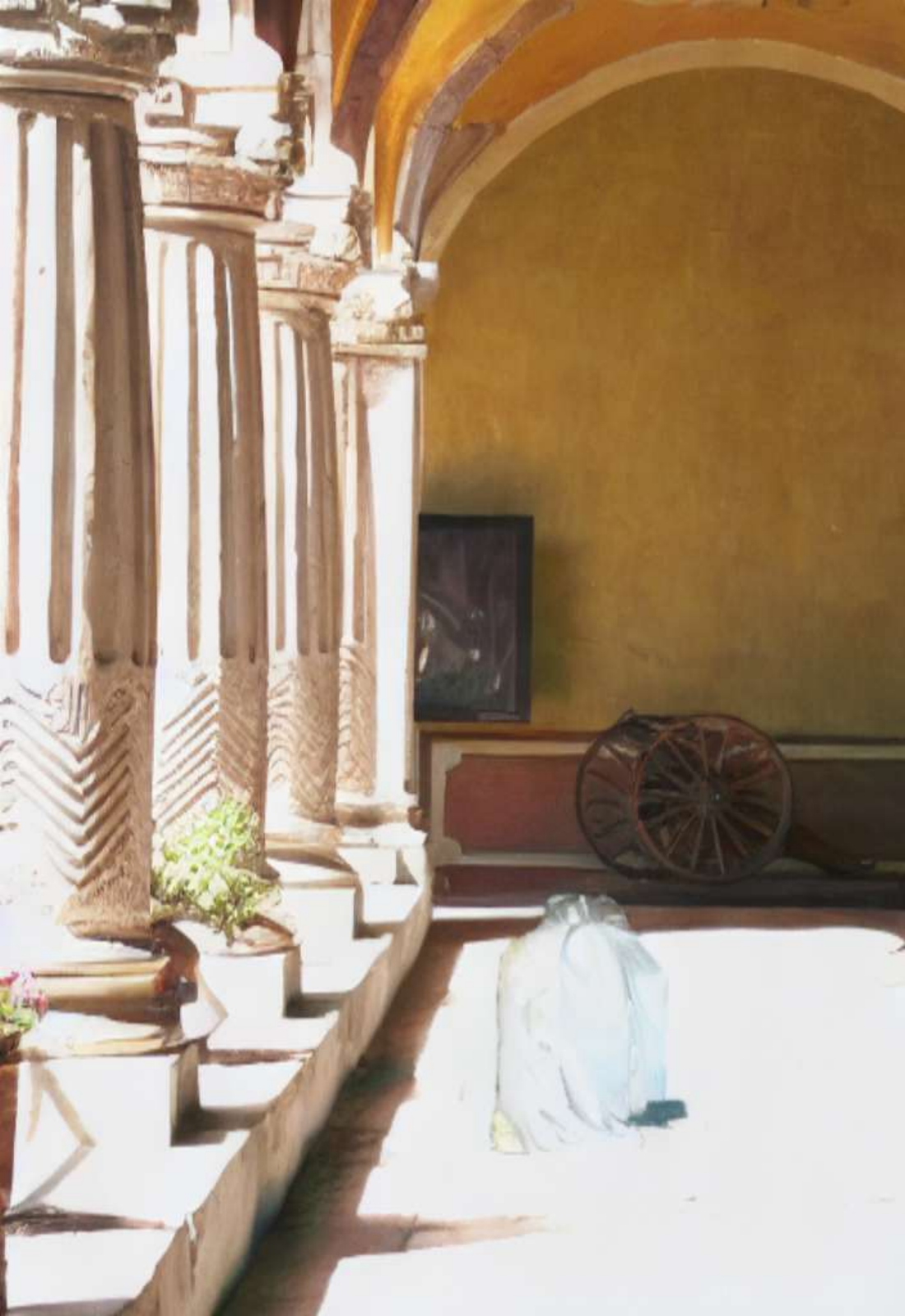}
\\[0mm]

% ==================== Row 2: Masks ====================
\includegraphics[
    width=0.155\textwidth,
    height=1.8cm,
    trim=8 8 8 8,
    clip
]{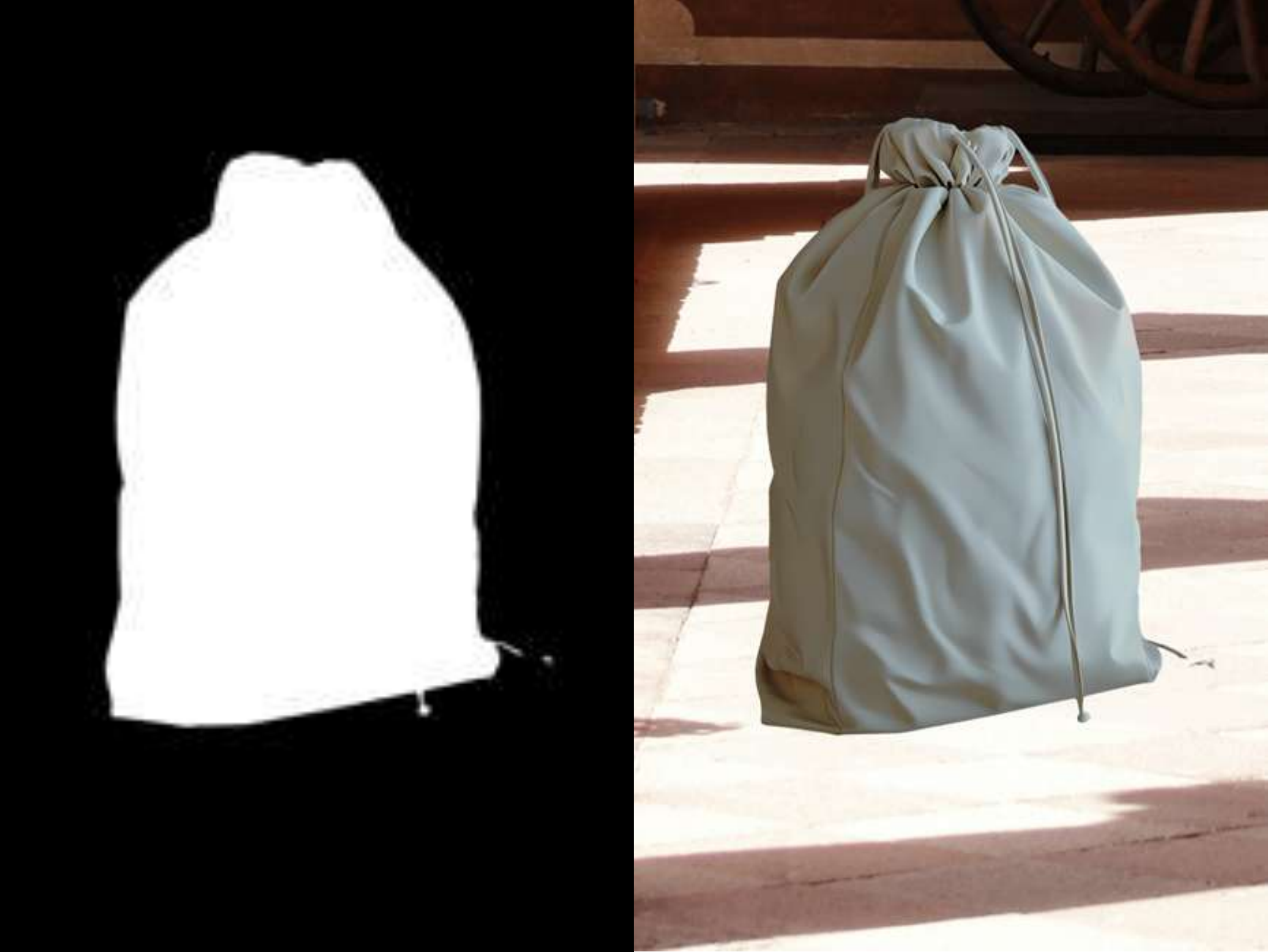}
&
\includegraphics[
    width=0.155\textwidth,
    height=1.8cm,
    trim=8 8 8 8,
    clip
]{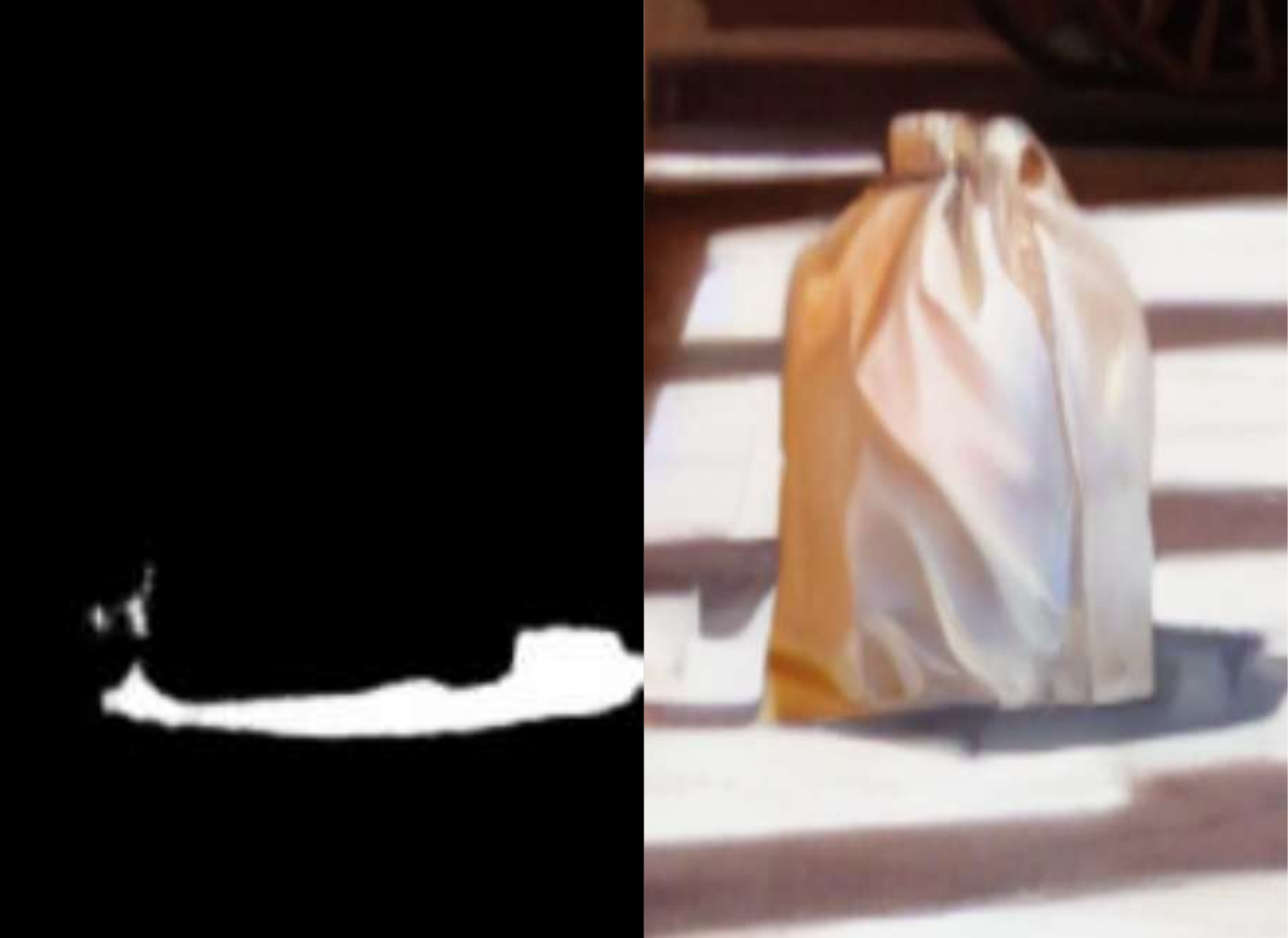}
&
\includegraphics[
    width=0.155\textwidth,
    height=1.8cm,
    trim=8 8 8 8,
    clip
]{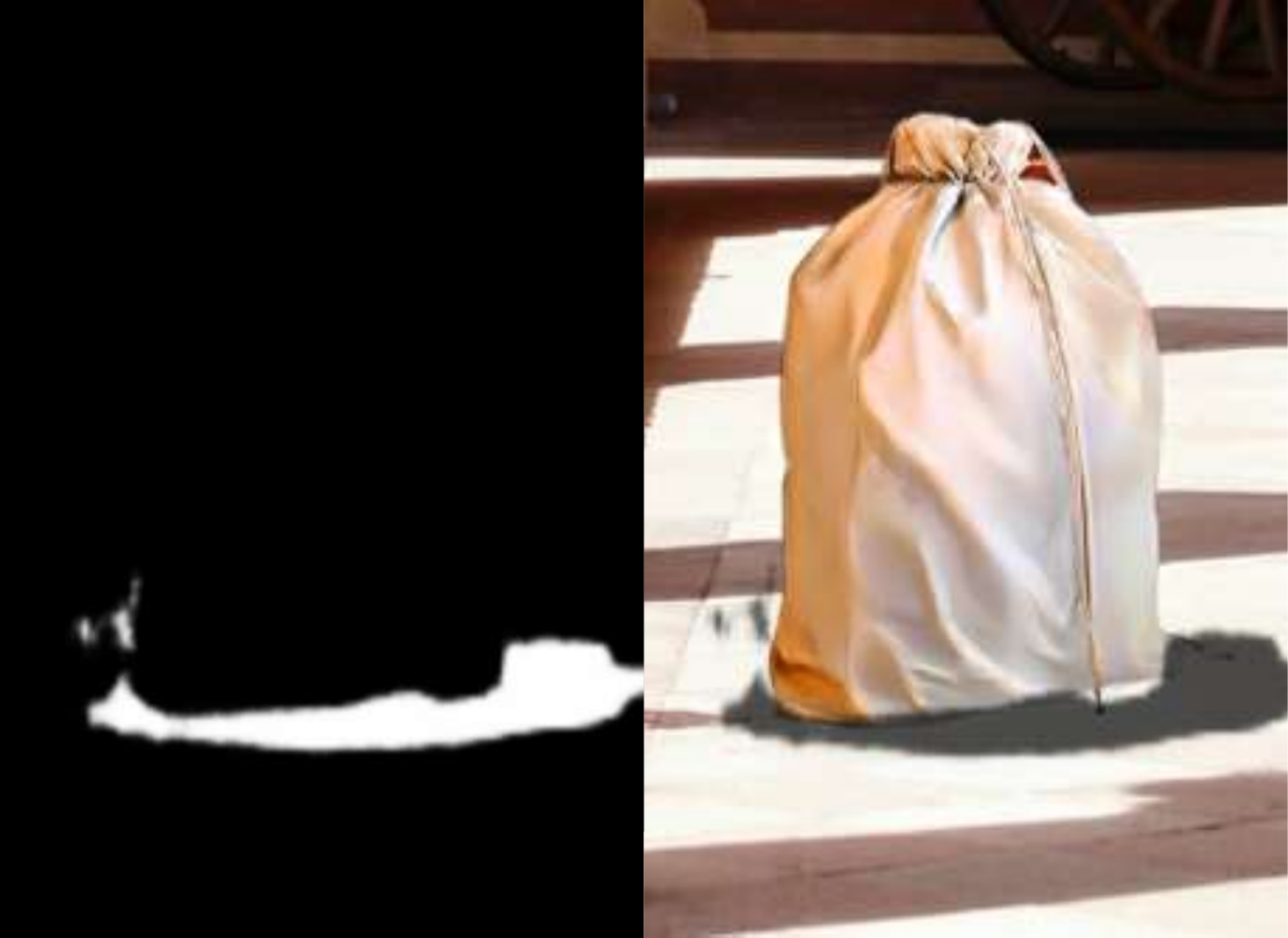}
&
\includegraphics[
    width=0.155\textwidth,
    height=1.8cm,
    trim=8 8 8 8,
    clip
]{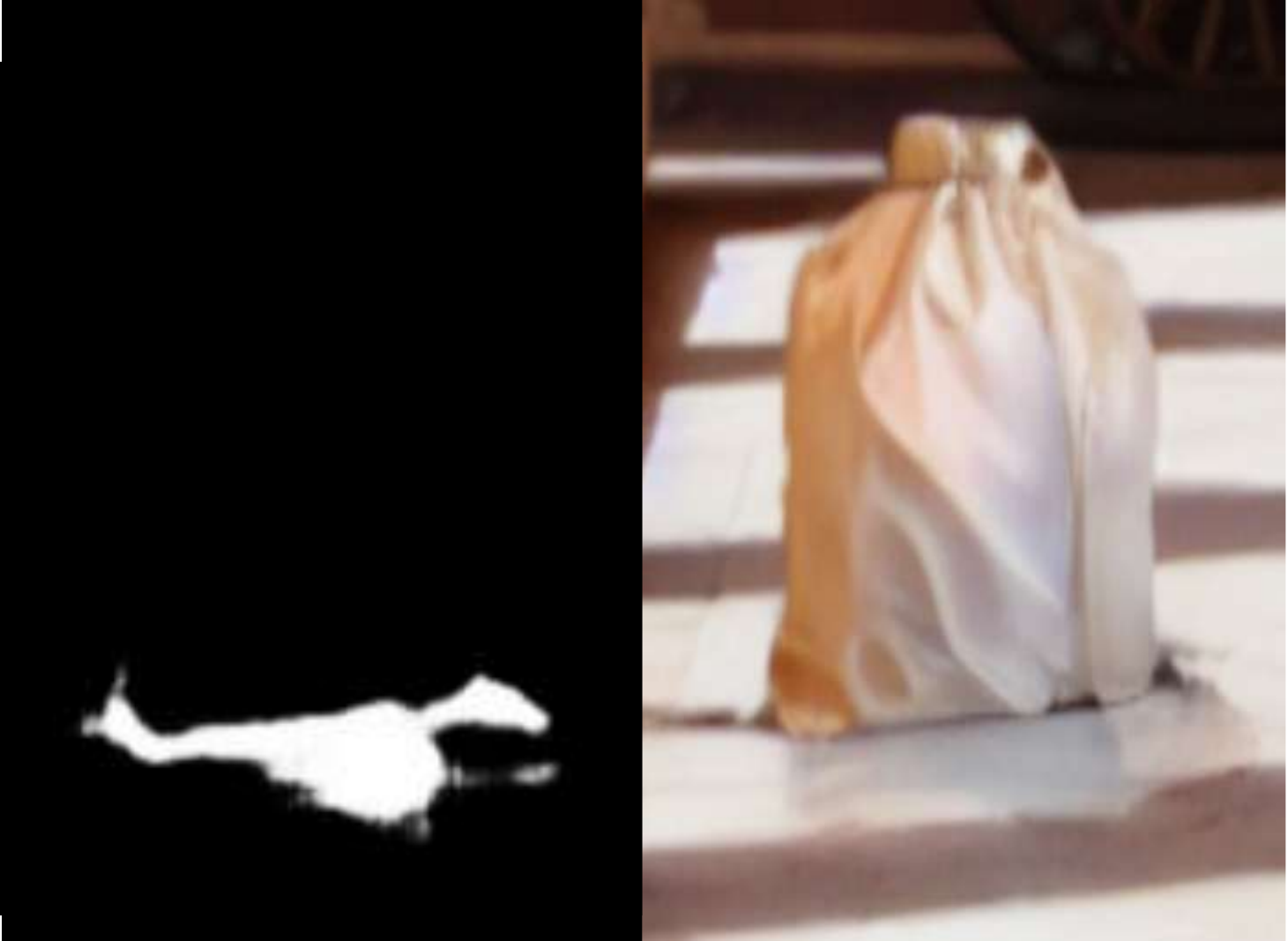}
&
\includegraphics[
    width=0.155\textwidth,
    height=1.8cm,
    trim=8 8 8 8,
    clip
]{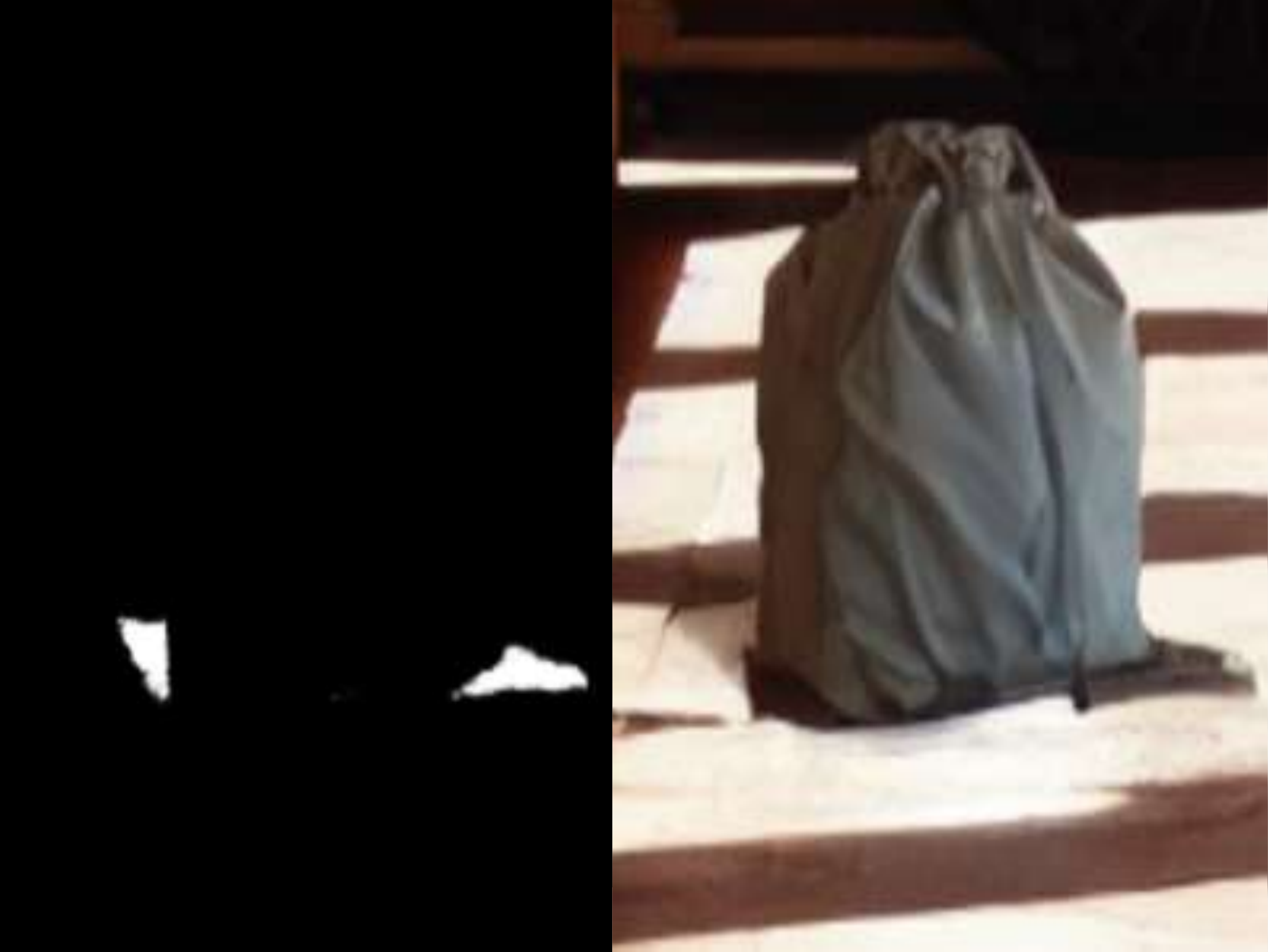}
&
\includegraphics[
    width=0.155\textwidth,
    height=1.8cm,
    trim=8 8 8 8,
    clip
]{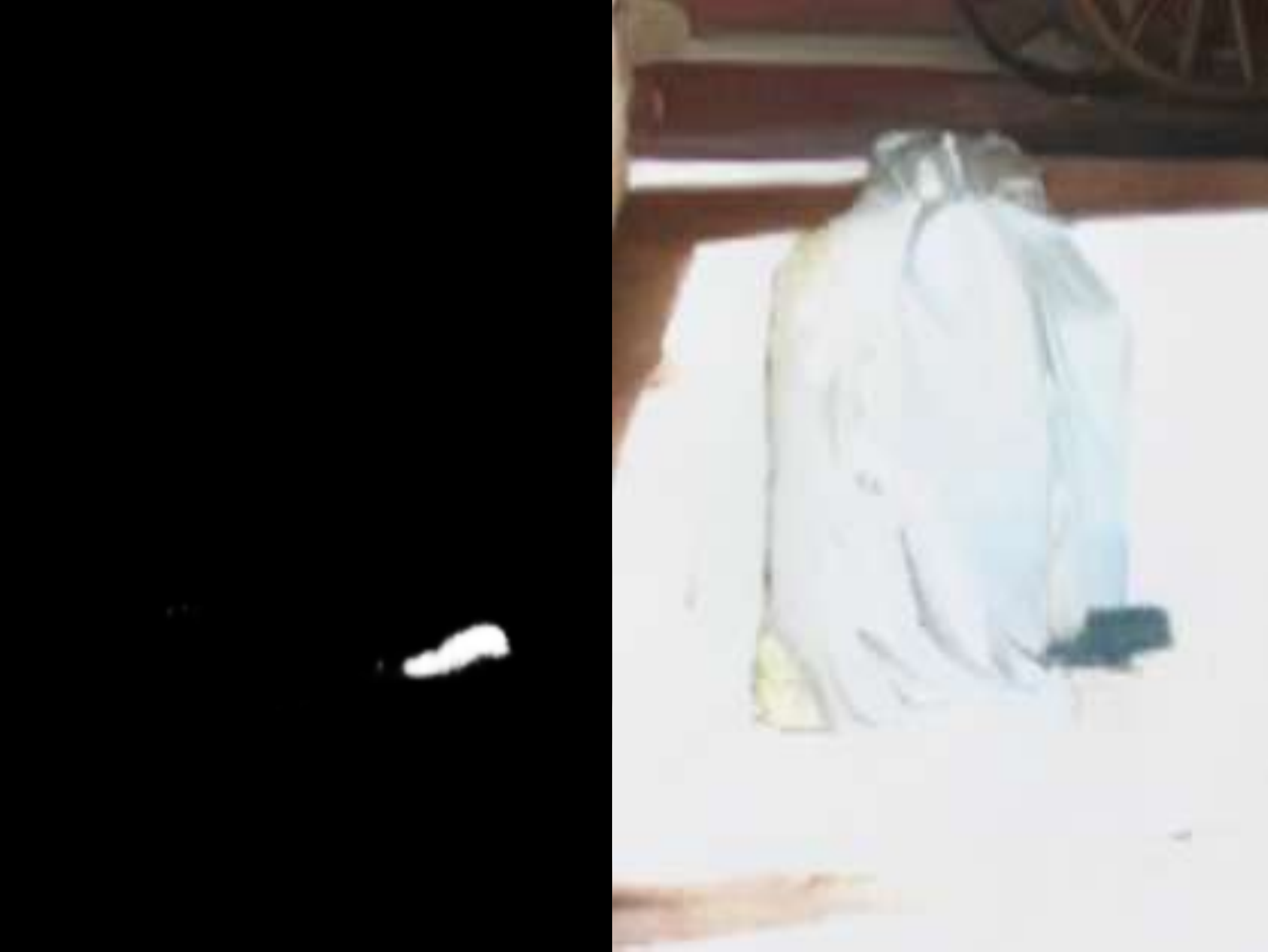}
\\[0.3mm]

% ==================== Column Labels ====================
\parbox[c]{0.155\textwidth}{
    \centering
    \small\textbf{\shortstack{(a) Input\\Composite}}
}
&
\parbox[c]{0.155\textwidth}{
    \centering
    \small\textbf{\shortstack{(b)\\Ours}}
}
&
\parbox[c]{0.155\textwidth}{
    \centering
    \small\textbf{\shortstack{(c) w/o\\Diffusion Refine}}
}
&
\parbox[c]{0.155\textwidth}{
    \centering
    \small\textbf{\shortstack{(d) w/o Coarse\\Shadow Prior}}
}
&
\parbox[c]{0.155\textwidth}{
    \centering
    \small\textbf{\shortstack{(e) w/o\\Reshading}}
}
&
\parbox[c]{0.155\textwidth}{
    \centering
    \small\textbf{\shortstack{(f) w/o\\Harmonization}}
}

\end{tabular}

\vspace{-1mm}

\caption{Component-wise qualitative ablation of iPAD. The first column shows the input composite image and its foreground mask. The remaining columns present the generated results and corresponding shadow masks under different component settings.}
\label{fig:ablation}

\vspace{-2mm}
\end{figure*}
\subsubsection{Component-wise Qualitative Ablation}
Fig.~\ref{fig:ablation} illustrates the effect of removing each component. The full model produces composites with both structurally plausible shadows and consistent foreground appearance. Removing diffusion refinement produces rigid shadows with less natural boundaries, while removing the coarse prior degrades shadow direction and global layout. Removing illumination harmonization or reshading increases foreground--background inconsistency due to illumination mismatch. These results indicate that the three components are complementary: foreground adaptation establishes illumination consistency, the physical prior constrains global shadow formation, and diffusion refinement recovers realistic local appearance.

\begin{figure}[t]
    \centering
    \setlength{\tabcolsep}{1pt}
    \renewcommand{\arraystretch}{1.0}
    \newcommand{\ablationimg}[1]{%
        \raisebox{-0.5\height}{%
            \includegraphics[width=0.23\columnwidth]{#1}}%
    }
    \begin{tabular}{@{}c@{\hspace{2pt}}cccc@{}}
        & {\scriptsize Input}
        & {\scriptsize Normal}
        & {\scriptsize Coarse Shadow}
        & {\scriptsize Shadow Result} \\[2pt]

        {\scriptsize (a)}
        & \raisebox{-0.5\height}{\includegraphics[width=0.23\columnwidth]{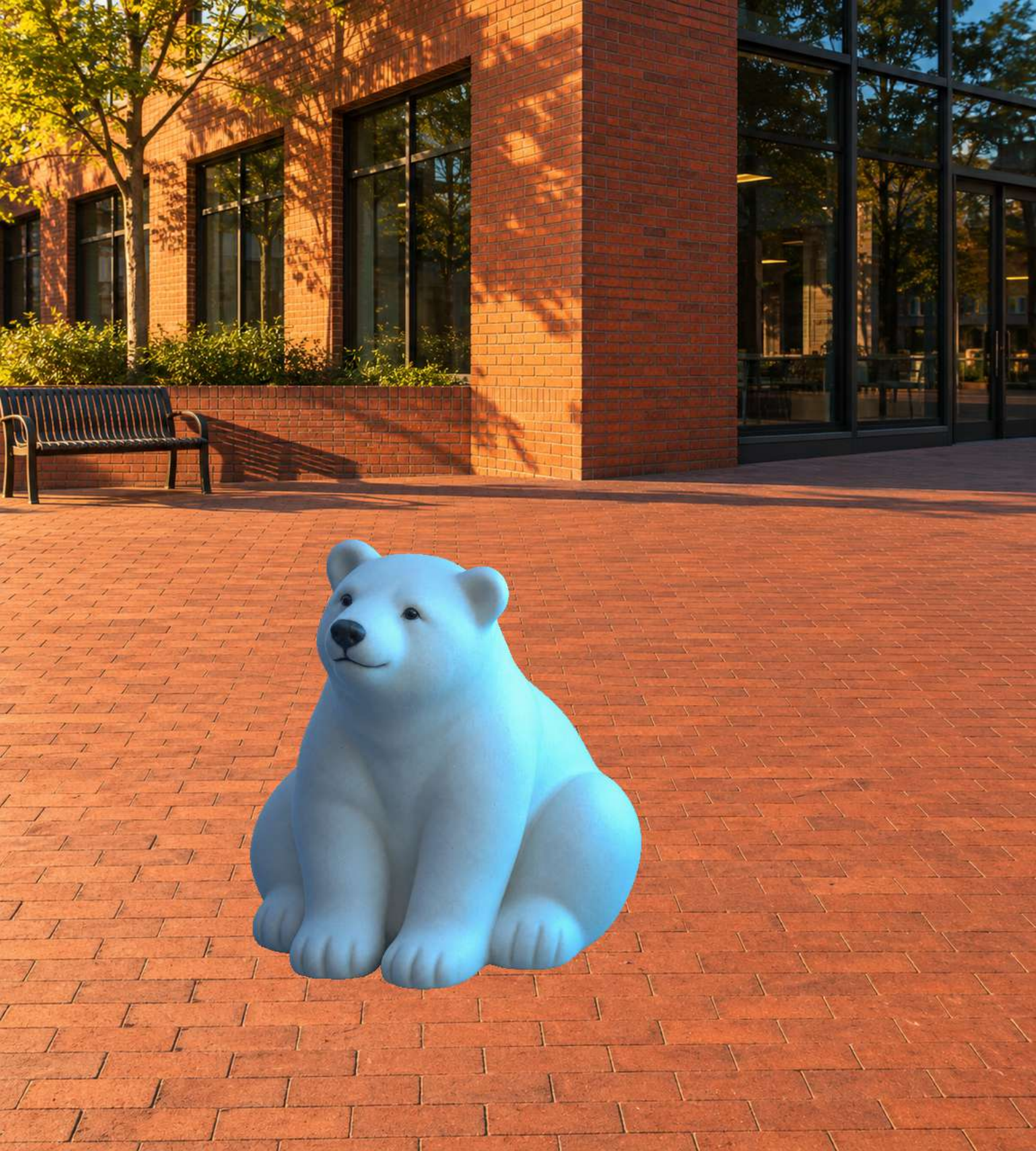}}
        & \raisebox{-0.5\height}{\includegraphics[width=0.23\columnwidth]{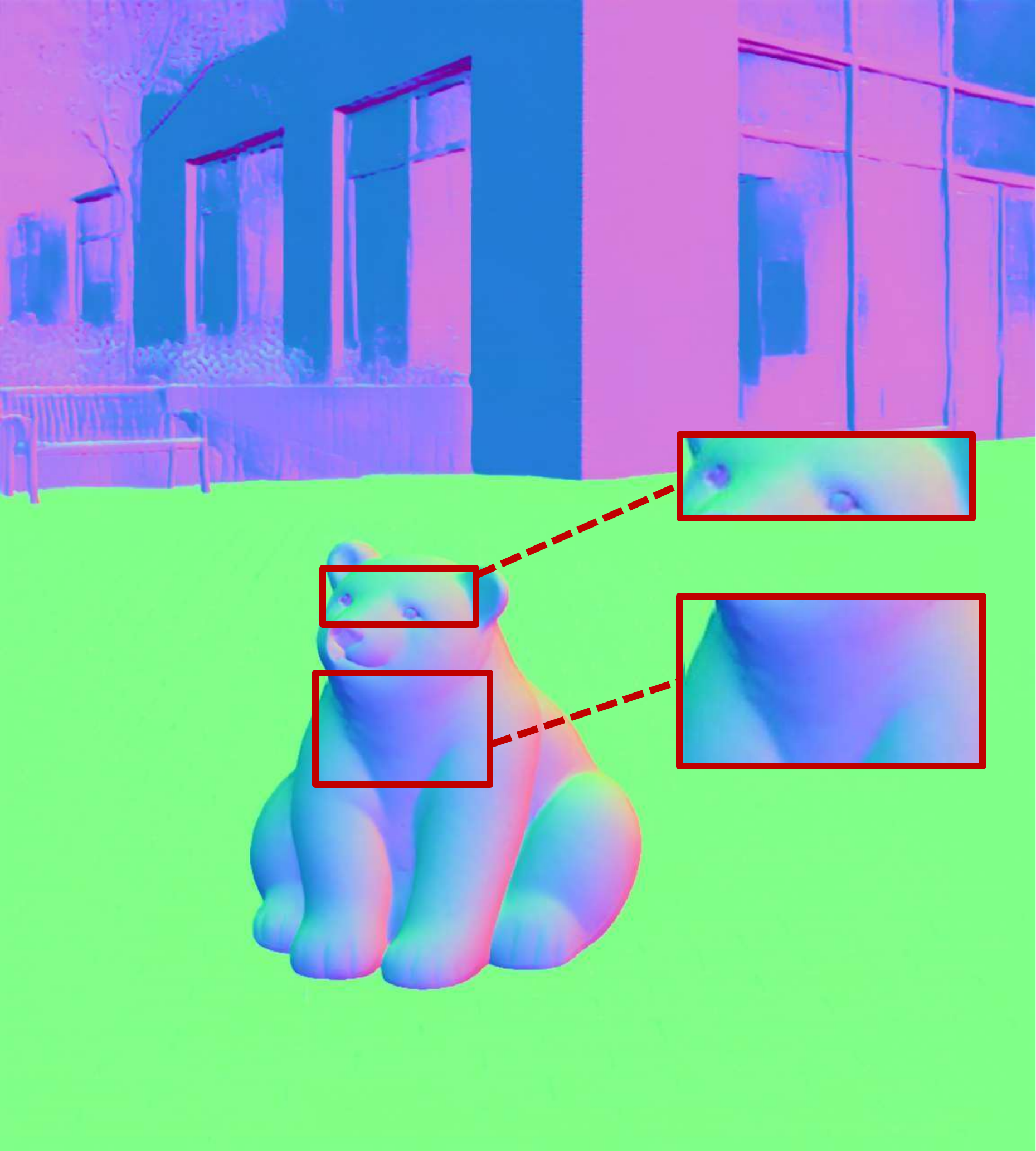}}
        & \raisebox{-0.5\height}{\includegraphics[width=0.23\columnwidth]{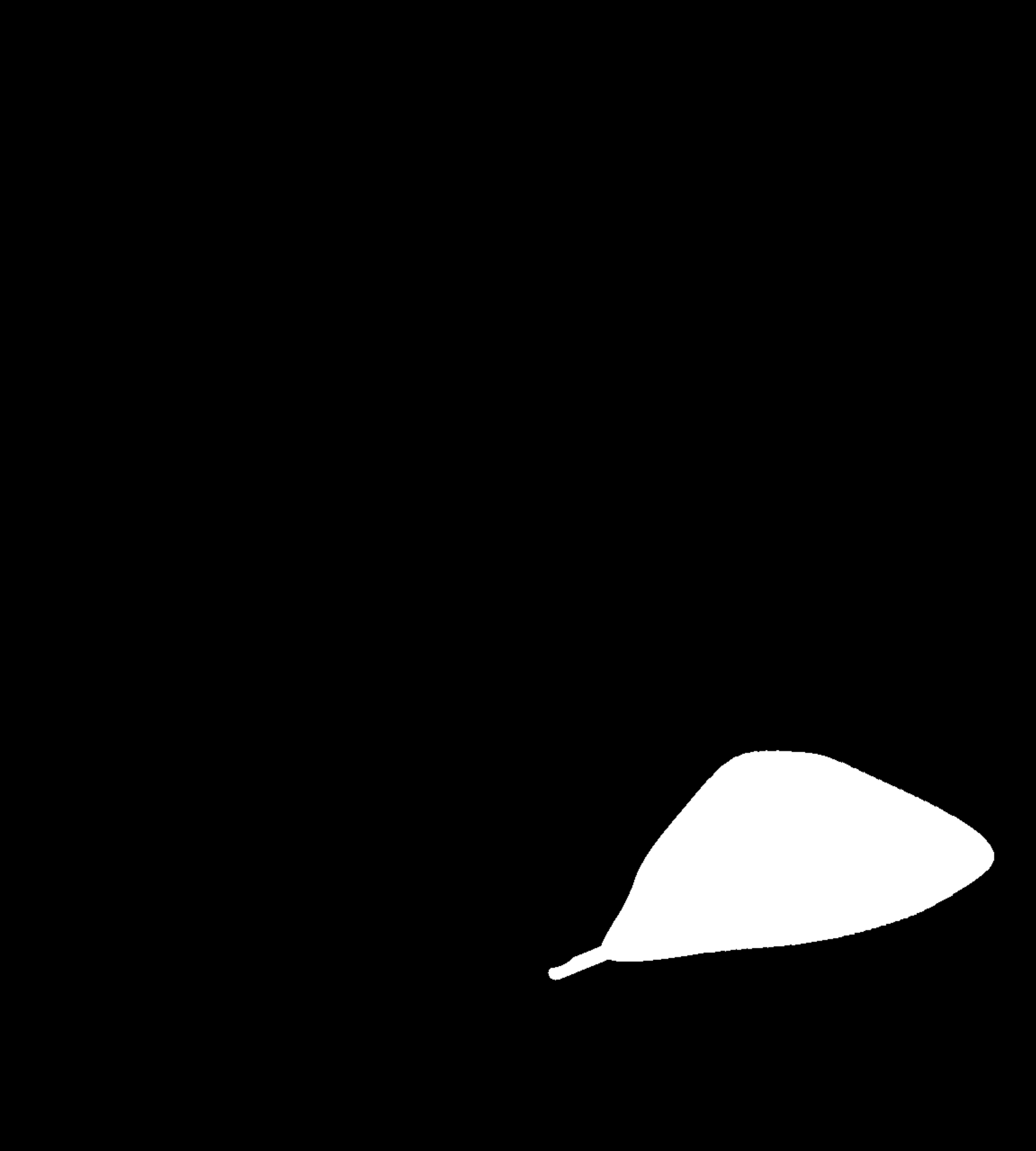}}
        & \raisebox{-0.5\height}{\includegraphics[width=0.23\columnwidth]{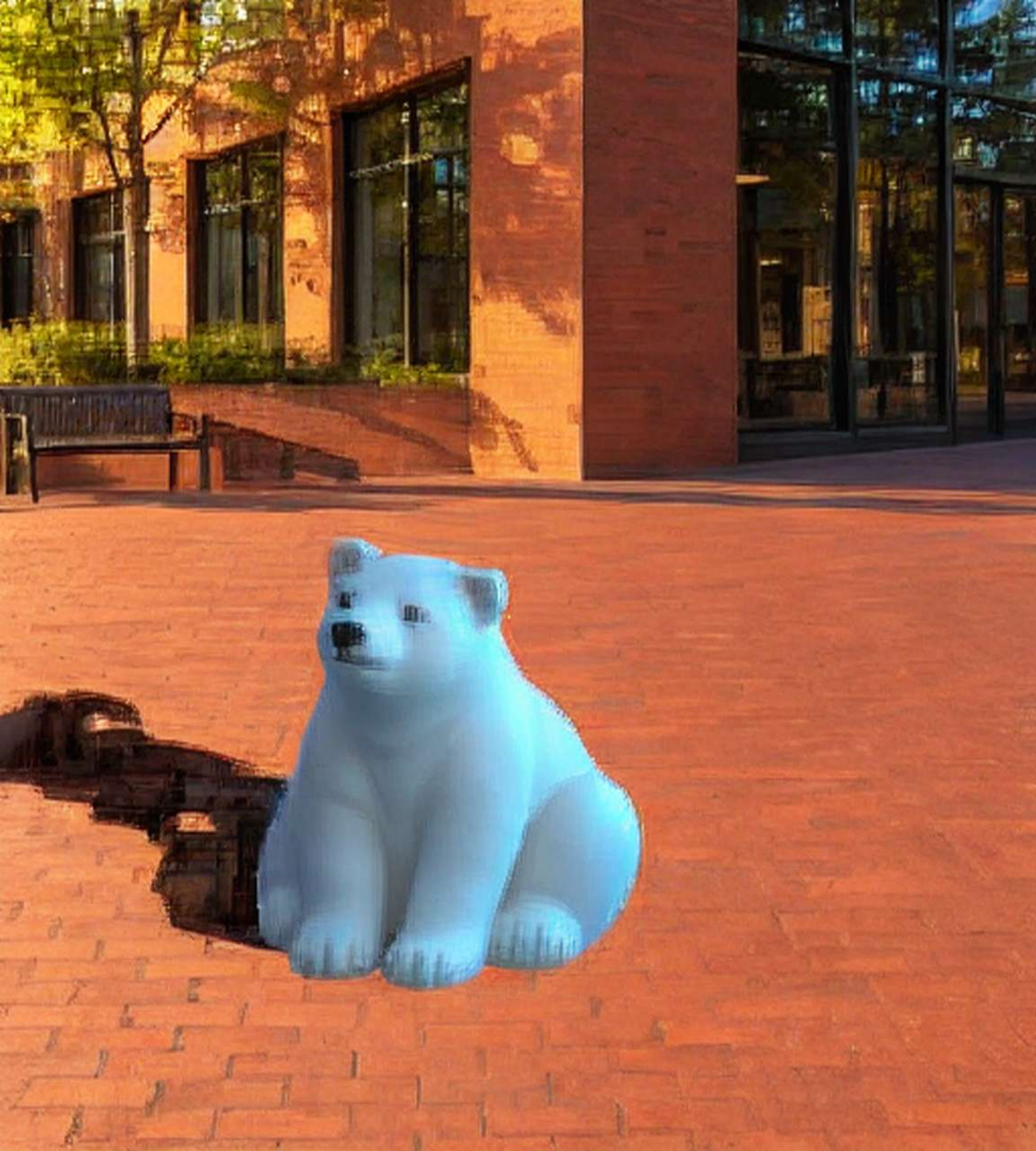}}
        \\
        \noalign{\vskip 2pt}

        {\scriptsize (b)}
        & \raisebox{-0.5\height}{\includegraphics[width=0.23\columnwidth]{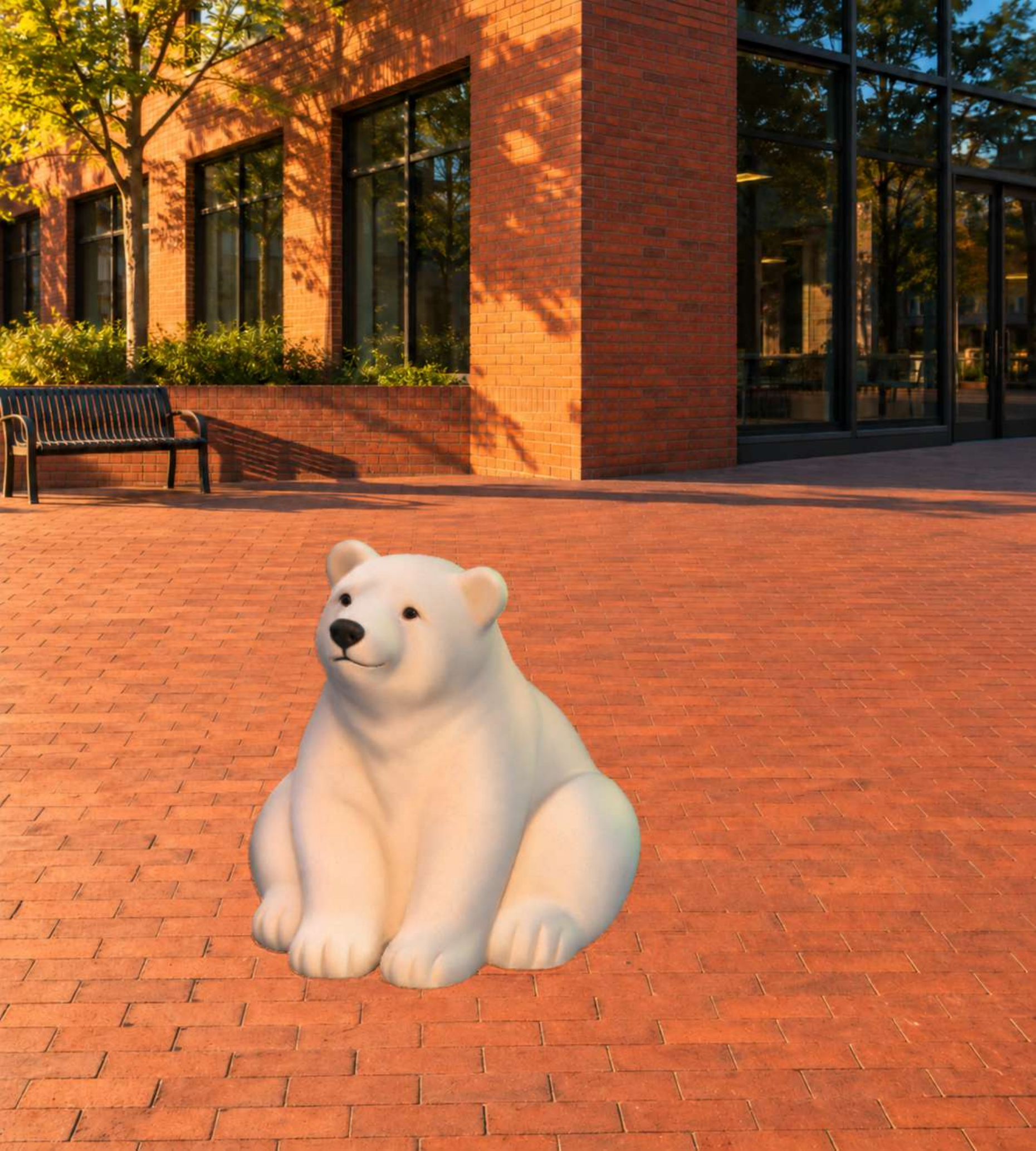}}
        & \raisebox{-0.5\height}{\includegraphics[width=0.23\columnwidth]{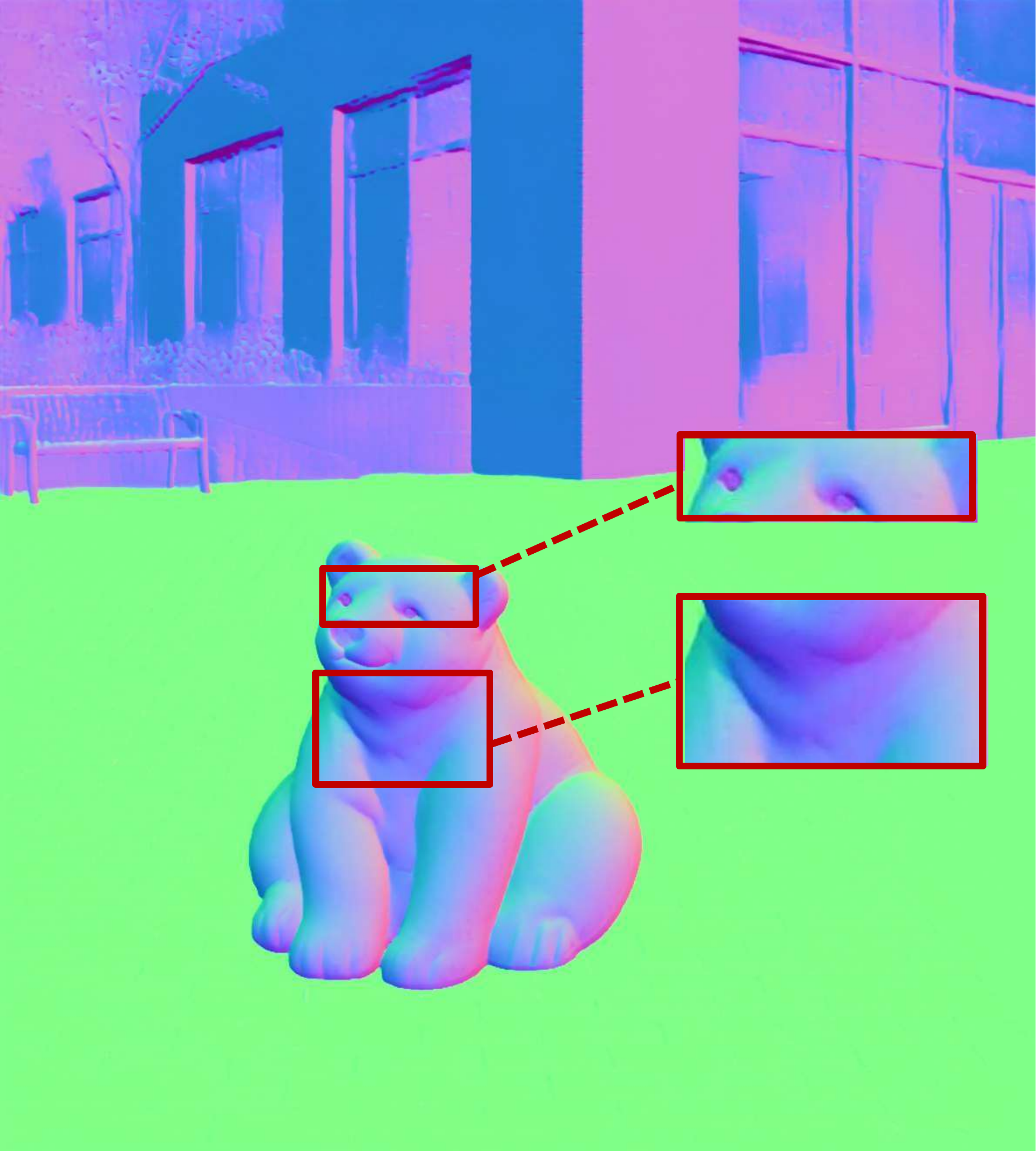}}
        & \raisebox{-0.5\height}{\includegraphics[width=0.23\columnwidth]{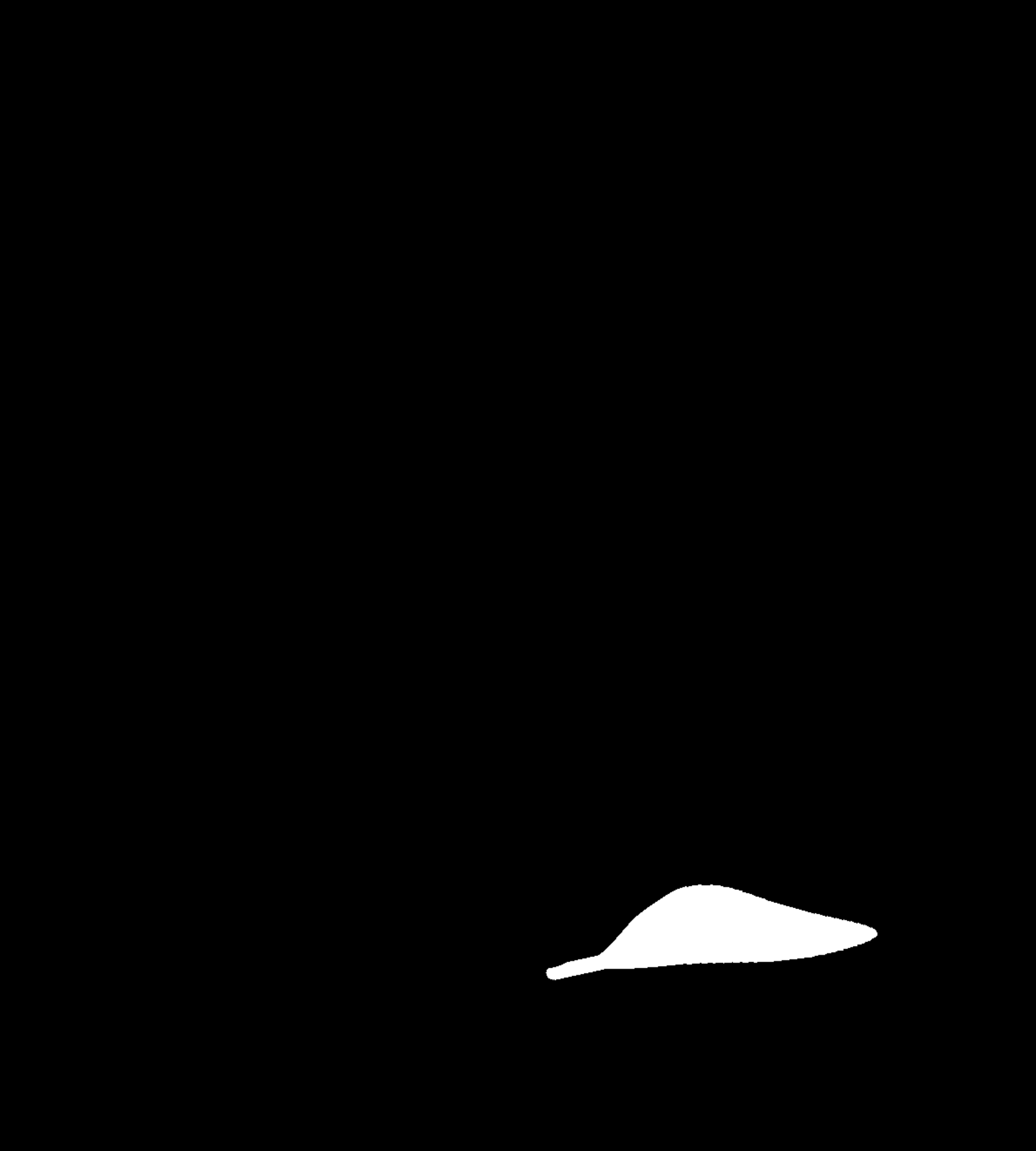}}
        & \raisebox{-0.5\height}{\includegraphics[width=0.23\columnwidth]{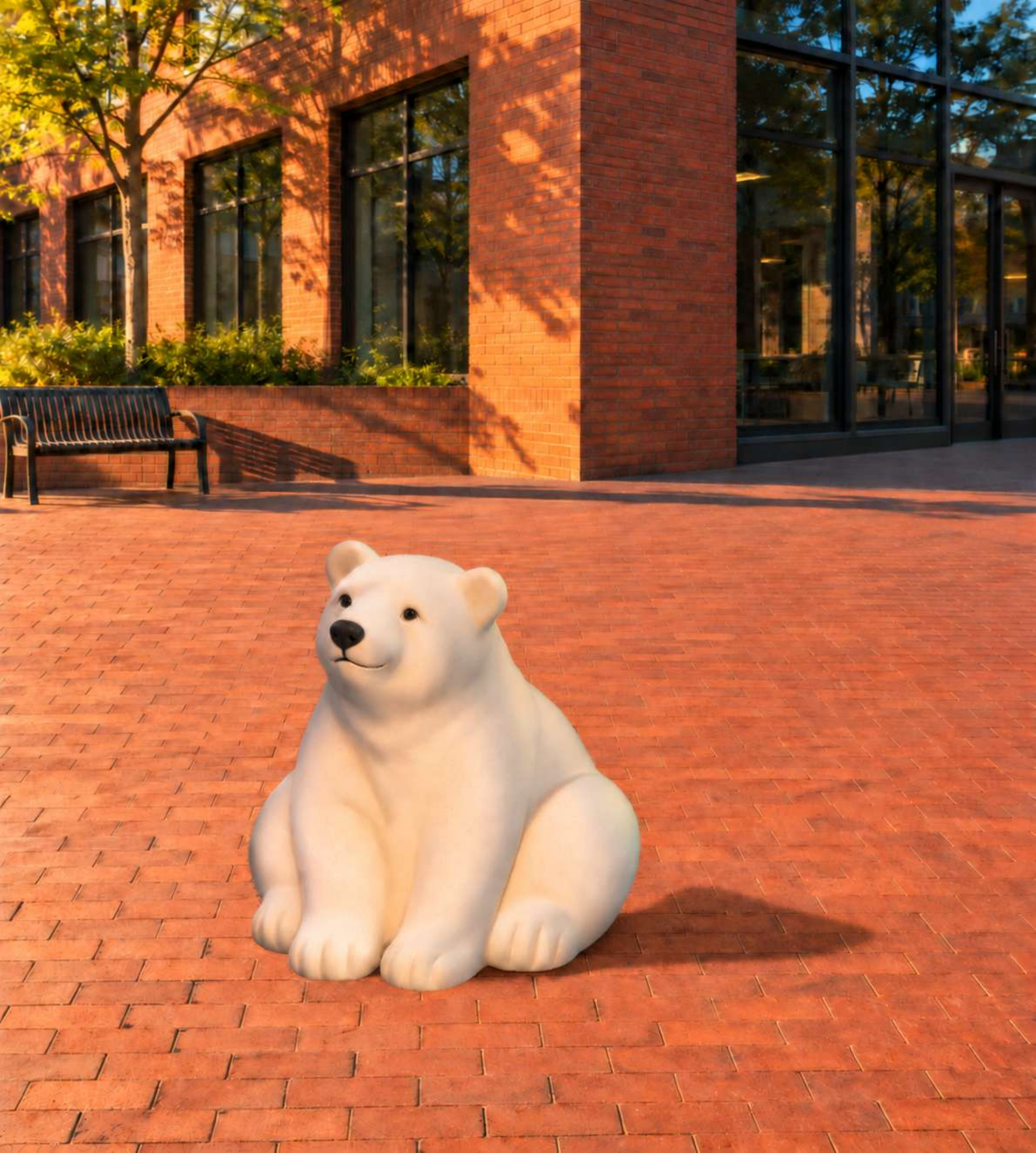}}
    \end{tabular}
    \caption{Effect of foreground harmonization and relighting on subsequent geometry estimation and shadow generation.
    The first column shows (a) the original composite and (b) the same composite after foreground harmonization and relighting.
    The remaining columns show the corresponding estimated surface normals, coarse shadow priors, and final shadow generation results.}
    \label{fig:ablation_dependencies}
    \vspace{-4pt}
\end{figure}
\subsubsection{Effect of Foreground Adaptation}
\label{sec:foreground_adaptation}
Fig.~\ref{fig:ablation_dependencies} compares geometry estimation and shadow generation before and after foreground harmonization and relighting. Starting from the same composite, row (a) directly uses the original input, while row (b) uses its harmonized and relit counterpart. Without foreground adaptation, the estimated surface normals are noisier and exhibit spatial misalignment in the recovered geometry, resulting in a displaced coarse shadow prior. Moreover, even when the coarse shadow direction is approximately correct, inconsistent foreground lighting can mislead the diffusion model, producing an incorrect shadow direction and blurry, noisy artifacts. After harmonization and relighting, the estimated normals better preserve the object structure, while the generated shadows exhibit more consistent layouts and cleaner local appearance. These observations suggest that foreground adaptation not only improves foreground--background appearance consistency but also provides important support for subsequent geometry estimation and shadow generation.

\begin{table*}[t]
\centering
\caption{Comparisons of coarse shadow priors on DESOBAv2. All variants use the same diffusion backbone, training data, optimization settings, and illumination-consistent conditional inputs, and differ only in the construction of the coarse shadow prior.}
\vspace{-3mm}
\label{tab:prior_strategy_comparison}

\setlength{\tabcolsep}{3pt}
\renewcommand{\arraystretch}{1.1}

\resizebox{\textwidth}{!}{%
\begin{tabular}{@{}lcccccccccccc@{}}
\toprule
\multirow{2}{*}{Coarse Prior}
& \multicolumn{6}{c}{BOS Test Images}
& \multicolumn{6}{c}{BOS-Free Test Images} \\
\cmidrule(lr){2-7}
\cmidrule(lr){8-13}
& GRMSE $\downarrow$
& LRMSE $\downarrow$
& GSSIM $\uparrow$
& LSSIM $\uparrow$
& GBER $\downarrow$
& LBER $\downarrow$
& GRMSE $\downarrow$
& LRMSE $\downarrow$
& GSSIM $\uparrow$
& LSSIM $\uparrow$
& GBER $\downarrow$
& LBER $\downarrow$\\

\midrule
No coarse prior
& 6.245
& 54.820
& 0.966
& 0.352
& 0.239
& 0.472
& 15.218
& 57.362
& 0.902
& 0.139
& 0.218
& 0.407 \\

Learned box prior
& 5.984
& 49.135
& 0.964
& 0.391
& 0.219
& 0.431
& \textbf{14.647}
& 52.184
& 0.911
& 0.163
& 0.189
& 0.356 \\

Geometry-guided physical prior
& \textbf{5.803}
& \textbf{46.376}
& \textbf{0.970}
& \textbf{0.418}
& \textbf{0.201}
& \textbf{0.398}
& 15.031
& \textbf{48.196}
& \textbf{0.917}
& \textbf{0.181}
& \textbf{0.169}
& \textbf{0.319} \\
\bottomrule
\end{tabular}}
\end{table*}

\begin{table*}[t]
\centering
\caption{Robustness to illumination-direction perturbations on DESOBAv2.}
\vspace{-3mm}
\label{tab:direction_sensitivity}

\setlength{\tabcolsep}{3pt}
\renewcommand{\arraystretch}{0.9}
\resizebox{\textwidth}{!}{%
\begin{tabular}{@{}lcccccccccccc@{}}
\toprule
\multirow{2}{*}{Direction Perturbation}
& \multicolumn{6}{c}{BOS Test Images}
& \multicolumn{6}{c}{BOS-Free Test Images} \\
\cmidrule(lr){2-7}
\cmidrule(lr){8-13}
& GRMSE $\downarrow$
& LRMSE $\downarrow$
& GSSIM $\uparrow$
& LSSIM $\uparrow$
& GBER $\downarrow$
& LBER $\downarrow$
& GRMSE $\downarrow$
& LRMSE $\downarrow$
& GSSIM $\uparrow$
& LSSIM $\uparrow$
& GBER $\downarrow$
& LBER $\downarrow$ \\
\midrule
$0^\circ$ (iPAD)
& \textbf{5.803} & \textbf{46.376} & \textbf{0.970}
& \textbf{0.418} & \textbf{0.201} & \textbf{0.398}
& \textbf{15.031} & \textbf{48.196} & \textbf{0.917}
& \textbf{0.181} & \textbf{0.169} & \textbf{0.319} \\

$5^\circ$
& 5.951 & 47.992 & 0.968 & 0.406 & 0.208 & 0.412
& 15.273 & 49.323 & 0.914 & 0.167 & 0.176 & 0.333 \\

$10^\circ$
& 6.268 & 50.842 & 0.963 & 0.383 & 0.222 & 0.439
& 15.702 & 51.509 & 0.908 & 0.139 & 0.190 & 0.359 \\

$20^\circ$
& 6.967 & 56.989 & 0.950 & 0.324 & 0.253 & 0.501
& 16.647 & 55.902 & 0.895 & 0.076 & 0.222 & 0.420 \\
\bottomrule
\end{tabular}}
\end{table*}

\subsubsection{Controlled Comparison of Coarse Shadow Priors}
To isolate the effect of coarse shadow guidance, we compare three variants under the same diffusion backbone, training data, optimization settings, and illumination-consistent conditional inputs: \textit{(1)} \emph{no coarse prior}, where shadow structure is inferred only from the relit image and foreground mask; \textit{(2)} \emph{learned box prior}, where a coarse shadow region is predicted from data; and \textit{(3)} our \emph{geometry-guided physical prior}, constructed from the estimated scene geometry and shadow projection direction.

As shown in Tab.~\ref{tab:prior_strategy_comparison}, our geometry-guided physical prior achieves the best scores on all six metrics on BOS and five of the six metrics on BOS-free. On BOS, it reduces LRMSE from 49.135 to 46.376 and LBER from 0.431 to 0.398 compared with the learned box prior, corresponding to relative improvements of 5.6\% and 7.7\%, respectively, while increasing LSSIM from 0.391 to 0.418. On BOS-free, it reduces LRMSE from 52.184 to 48.196 and LBER from 0.356 to 0.319, corresponding to relative improvements of 7.6\% and 10.4\%, respectively, while increasing LSSIM from 0.163 to 0.181. These results support the effectiveness of geometry-guided shadow projection in improving local reconstruction, structural similarity, and shadow-mask accuracy. Although GRMSE on BOS-free remains higher than that of the learned box prior (15.031 vs.\ 14.647), the physical prior improves all other metrics on this subset.

\subsubsection{Sensitivity to Illumination Direction}
We further evaluate robustness to illumination-estimation errors by perturbing the estimated shadow-projection direction by $5^\circ$, $10^\circ$, and $20^\circ$ while keeping all other components unchanged. As shown in Table~\ref{tab:direction_sensitivity}, iPAD remains stable under small perturbations and gradually degrades as the angular error increases, demonstrating tolerance to moderate direction-estimation errors while confirming that the estimated illumination direction provides meaningful guidance for global shadow structure.
\begin{table}[t]
\centering
\caption{User study on physical plausibility and visual naturalness. Preference denotes the percentage of trials in which a method is selected as the best result. Mean ratings are computed on a five-point scale, with higher values indicating better results.}
\vspace{-3mm}
\label{tab:user_study}

\small
\setlength{\tabcolsep}{4pt}
\renewcommand{\arraystretch}{1.1}

\resizebox{\linewidth}{!}{%
\begin{tabular}{@{}lcccc@{}}
\toprule
\multirow{2}{*}{Method}
& \multicolumn{2}{c}{Preference (\%) $\uparrow$}
& \multicolumn{2}{c}{Mean Rating $\uparrow$} \\
\cmidrule(lr){2-3}
\cmidrule(lr){4-5}
& \shortstack{Physical\\Plausibility}
& \shortstack{Visual\\Naturalness}
& \shortstack{Physical\\Plausibility}
& \shortstack{Visual\\Naturalness} \\
\midrule

SGDiffusion
& 22.14 & 19.86 & 3.31 & 2.84 \\

GPSDiffusion
& 22.86 & 21.43 & 3.68 & 3.97 \\

\textbf{iPAD (Ours)}
& \textbf{55.00} & \textbf{58.71}
& \textbf{4.13} & \textbf{4.17} \\

\bottomrule
\end{tabular}%
}

\end{table}
\subsection{User Study}

We conduct a user study with 35 participants on 20 real-world foreground--background pairs. Participants compare anonymized and randomly ordered results from SGDiffusion, GPSDiffusion, and iPAD according to two criteria: \textit{(1)} physical plausibility of the cast shadow and \textit{(2)} overall visual naturalness of the composite. Each result is additionally scored using a five-point scale, where 5 indicates the best quality. As shown in Table~\ref{tab:user_study}, iPAD achieves the highest preference rates and average scores on both criteria, demonstrating improved physical plausibility and visual coherence compared with existing methods.

% \input{tables/User_Study}
% \section{Conclusion and Limitations}

% We presented \textbf{Physical-Anchor Diffusion (PAD)}, a coarse-to-fine framework for shadow-aware image compositing that integrates illumination-consistent foreground adaptation, geometry-guided shadow construction, and diffusion refinement. Experiments on DESOBAv2 demonstrate improved structural fidelity and local reconstruction quality, particularly on the challenging BOS-free subset, while ablations verify the effectiveness of the proposed components.

% PAD has three limitations. The coarse prior relies on a dominant illumination direction; however, it only provides structural guidance for diffusion refinement, which reduces the impact of moderate illumination estimation errors. Nevertheless, complex
% multi-light conditions remain challenging. Geometry and illumination estimation errors may propagate to refinement, and diffusion refinement remains computationally expensive for real-time applications.

% PAD is modular with respect to intrinsic decomposition, illumination estimation, and geometry reconstruction models. Future work will explore uncertainty-aware projection, richer illumination modeling, efficient diffusion refinement, and extensions to video and multi-object compositing.
\section{Conclusion and Discussion}

% We presented \textbf{Physical-Anchor Diffusion (PAD)}, a coarse-to-fine framework for shadow-aware image compositing. PAD first establishes scene-consistent foreground appearance and illumination before shadow reasoning, and then explicitly constructs a coarse shadow hypothesis from scene geometry and estimated illumination through physical projection. This physically grounded structure anchors global shadow formation, while diffusion focuses on refining realistic local appearance. Experiments on DESOBAv2 demonstrate improved shadow structural fidelity and local reconstruction quality, particularly on the challenging BOS-free subset, while controlled studies validate the effectiveness and robustness of physical anchoring.
\noindent\textbf{Conclusion.}\hspace{0.5em}%
We presented \textbf{Intrinsic Harmonization with Physical-Anchor Diffusion (iPAD)}, a coarse-to-fine framework for shadow-aware image compositing. iPAD first establishes scene-consistent foreground appearance and illumination, then constructs a coarse shadow hypothesis from scene geometry and estimated illumination for diffusion refinement. Experiments on DESOBAv2 demonstrate improved shadow structural fidelity and local reconstruction quality, particularly on the challenging BOS-free subset, while controlled studies validate the effectiveness and robustness of physical anchoring.

\noindent\textbf{Limitations.}\hspace{0.5em}%
iPAD has several limitations. First, the physical anchor assumes a dominant illumination direction, which may be insufficient for complex multi-light environments. Second, the framework depends on estimated geometry and illumination, and errors in these intermediate predictions can propagate to the coarse shadow prior and subsequent refinement. Although diffusion can tolerate moderate perturbations in the physical anchor, substantial estimation errors may still lead to inaccurate shadow structures. Finally, diffusion refinement introduces considerable computational and memory overhead, limiting the applicability of the current framework to real-time scenarios.

\noindent\textbf{Future Work.}\hspace{0.5em}%
The modular design of iPAD allows it to benefit from advances in its individual components, potentially improving the quality and realism of the resulting composites. Future work will explore more accurate shadow projection with improved contact consistency, richer illumination modeling, and more efficient refinement, while extending the framework to video compositing and scenes with more complex shadow-receiving surfaces.

% \section*{LLM Usage Statement}
% We used ChatGPT (OpenAI) for language polishing and grammar checking of the manuscript. The authors reviewed all revisions and take full responsibility for the final content.

% WARNING: do not forget to delete the supplementary pages from your submission 
% \input{sec/X_suppl}
\clearpage
\newpage
\appendix

\section{Failure Cases and Practical Limitations}
\label{sec:failure_cases}

\begin{figure}[t]
    \centering
    \setlength{\tabcolsep}{1.5pt}
    \renewcommand{\arraystretch}{1.0}
    \renewcommand{\tabularxcolumn}[1]{m{#1}}
    \captionsetup{justification=centering}

    \begin{tabularx}{\columnwidth}{
        @{}
        >{\centering\arraybackslash}m{0.23\columnwidth}
        *{3}{>{\centering\arraybackslash}X}
        @{}
    }
        &
        {\footnotesize\bfseries\mbox{Input}} &
        {\footnotesize\bfseries\mbox{Coarse Shadow}} &
        {\footnotesize\bfseries\mbox{Results}}
        \\[3pt]

        {\small\itshape Ambiguous\newline Contact} &
        \includegraphics[width=\linewidth]
            {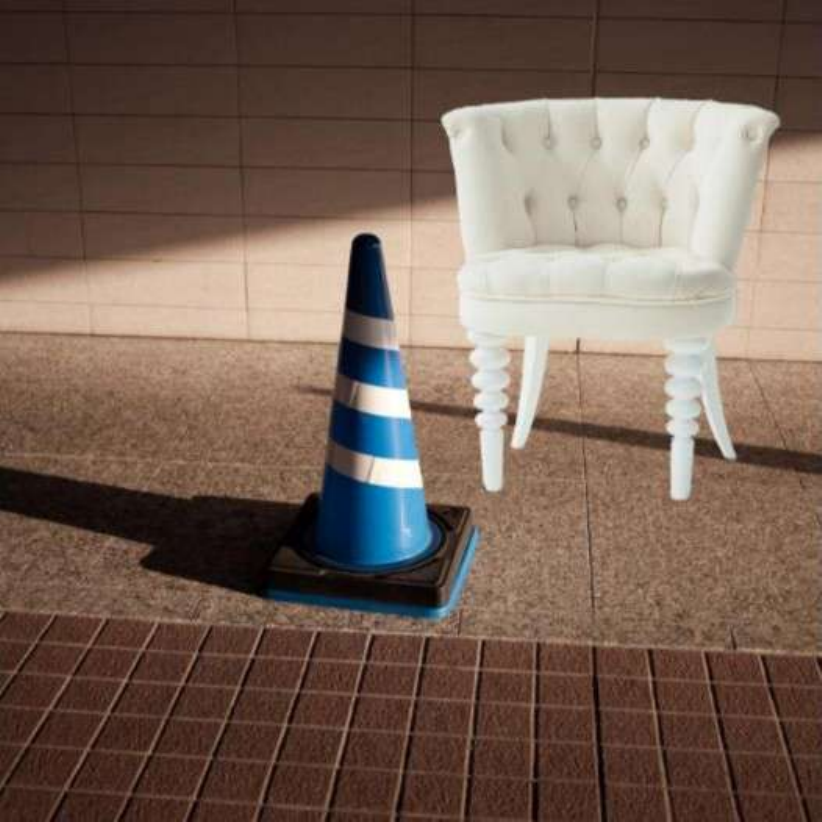} &
        \includegraphics[width=\linewidth]
            {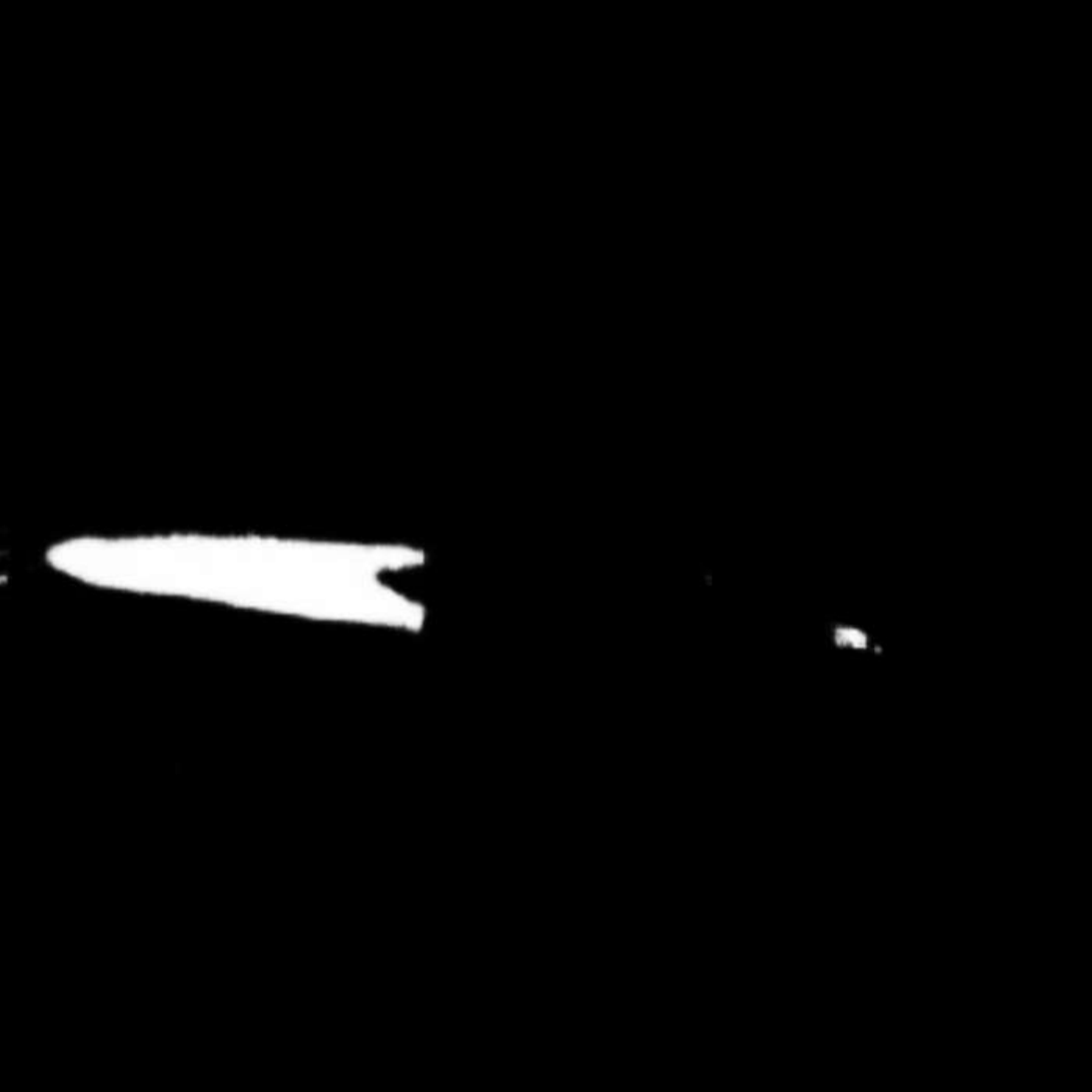} &
        \includegraphics[width=\linewidth]
            {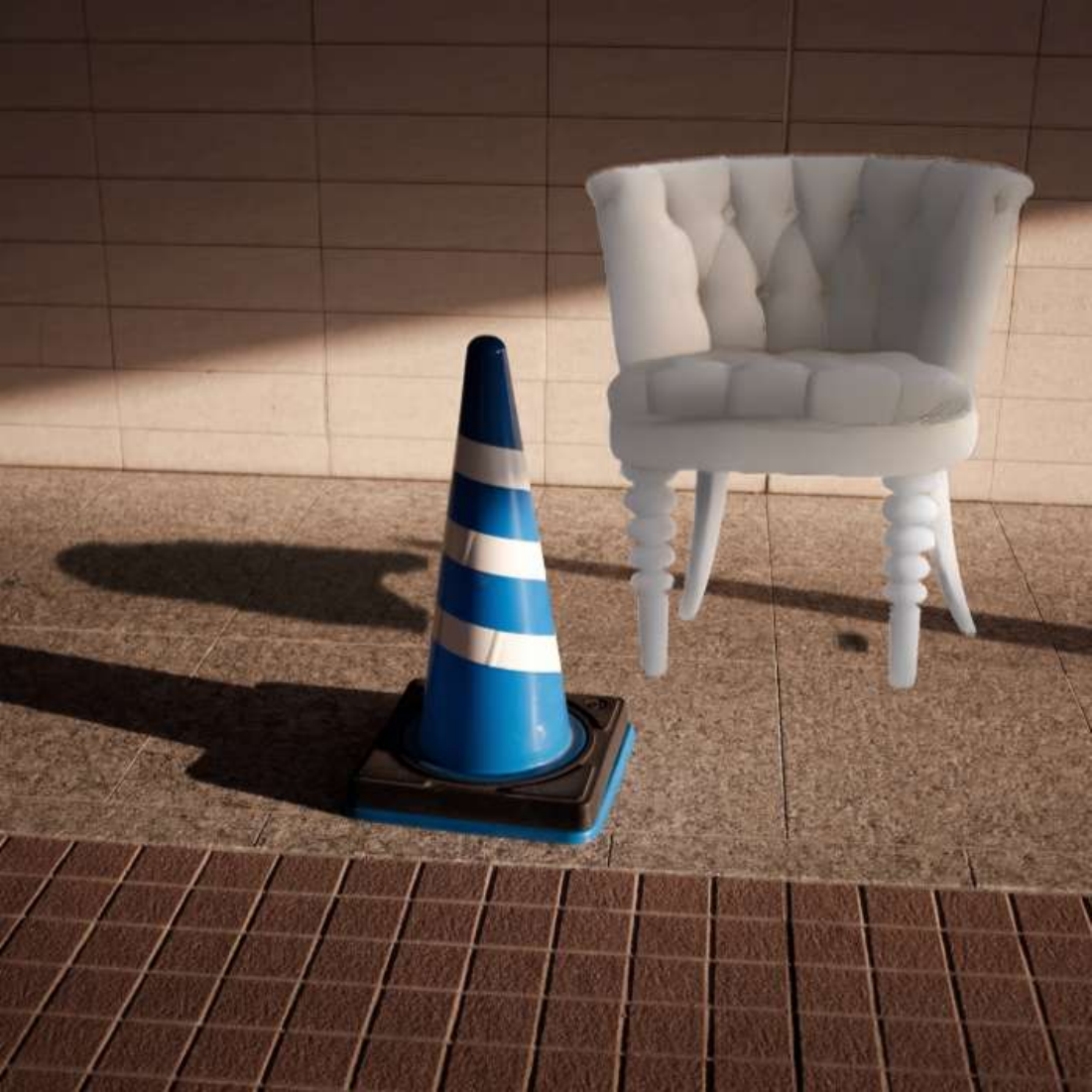}
        \\[3pt]

        {\small\itshape Ambiguous\newline Lighting} &
        \includegraphics[width=\linewidth]
            {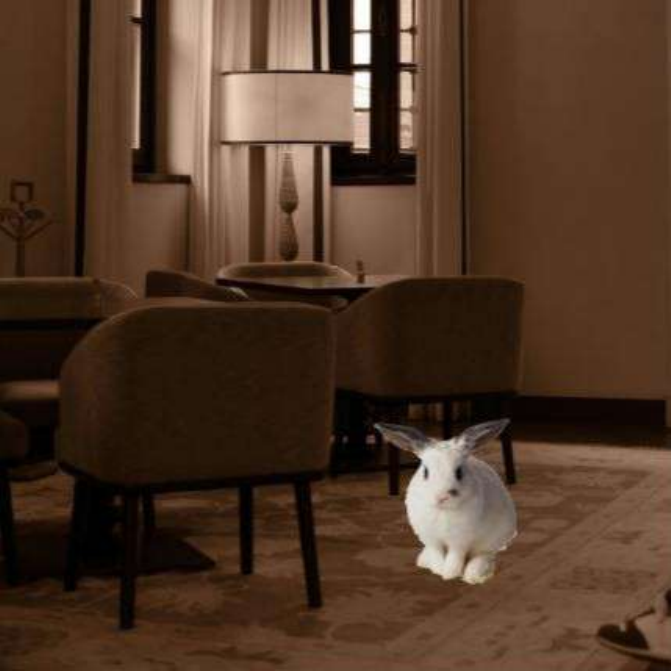} &
        \includegraphics[width=\linewidth]
            {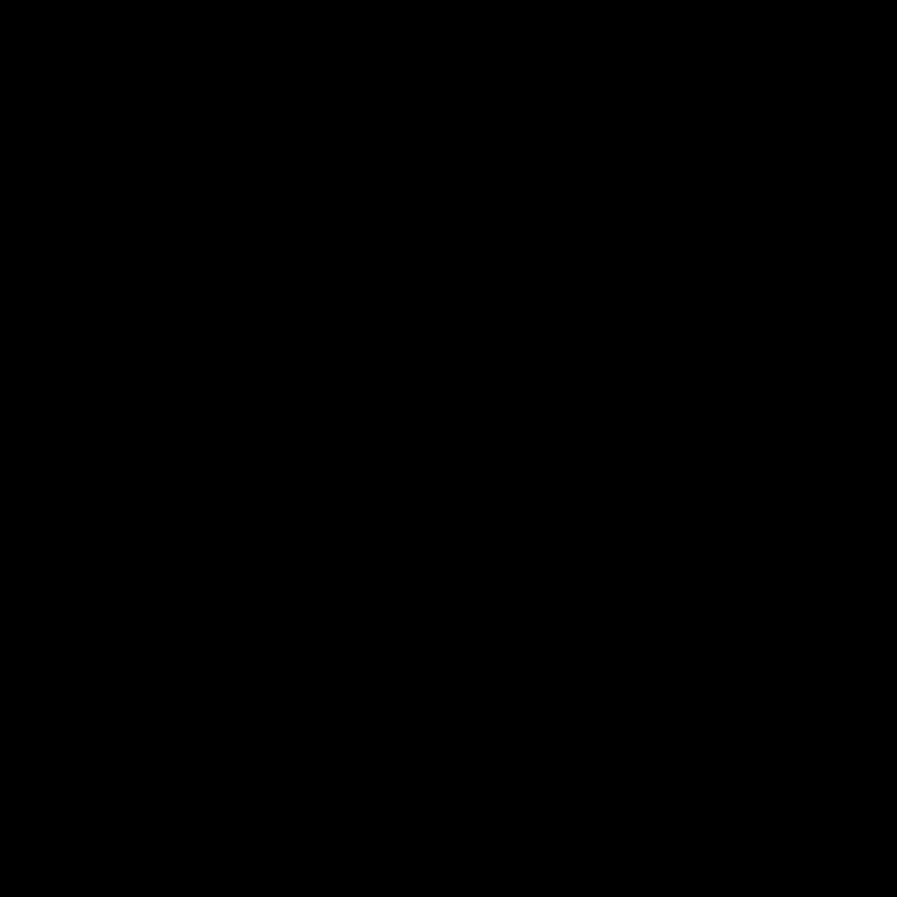} &
        \includegraphics[width=\linewidth]
            {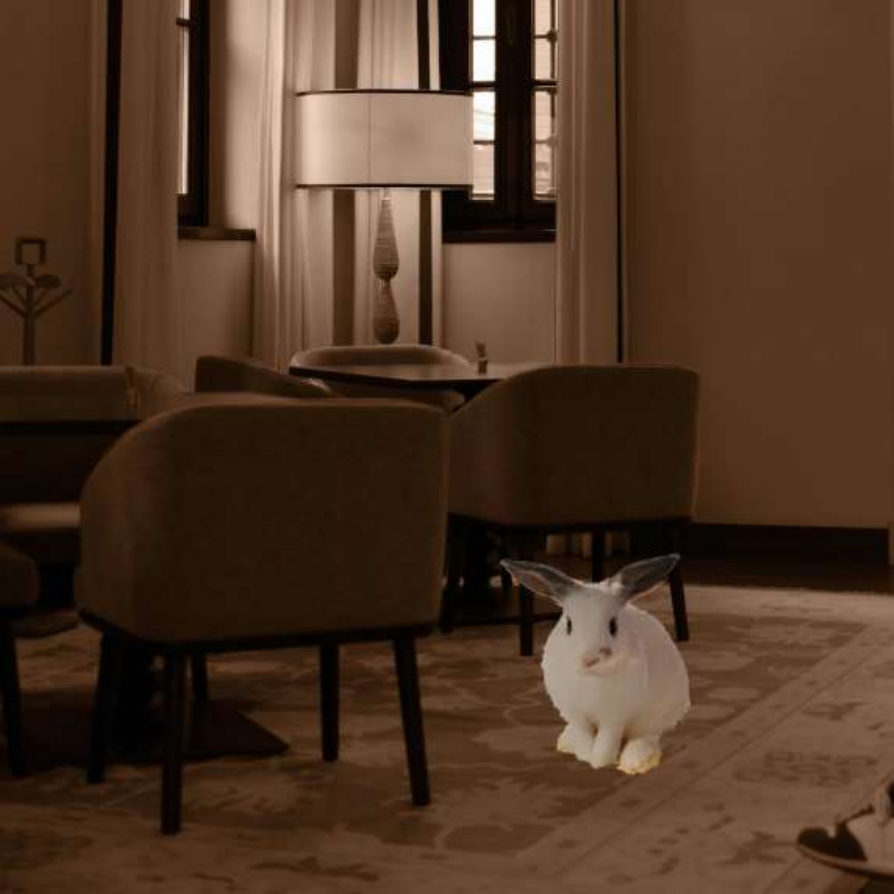}
        \\[3pt]

        {\small\itshape Reflection /\newline Transparency} &
        \includegraphics[width=\linewidth]
            {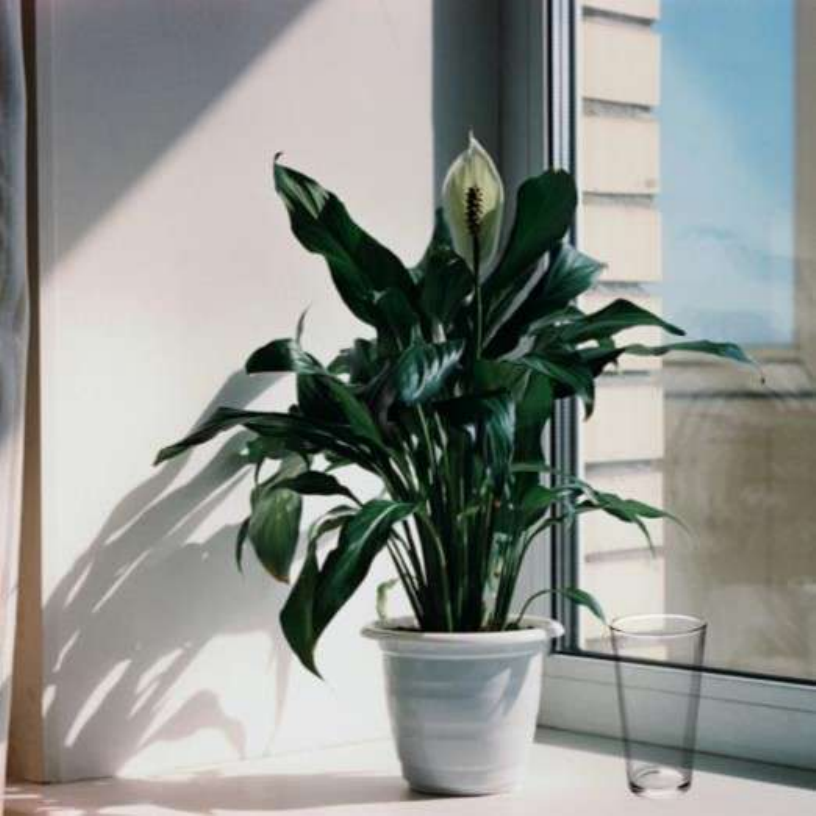} &
        \includegraphics[width=\linewidth]
            {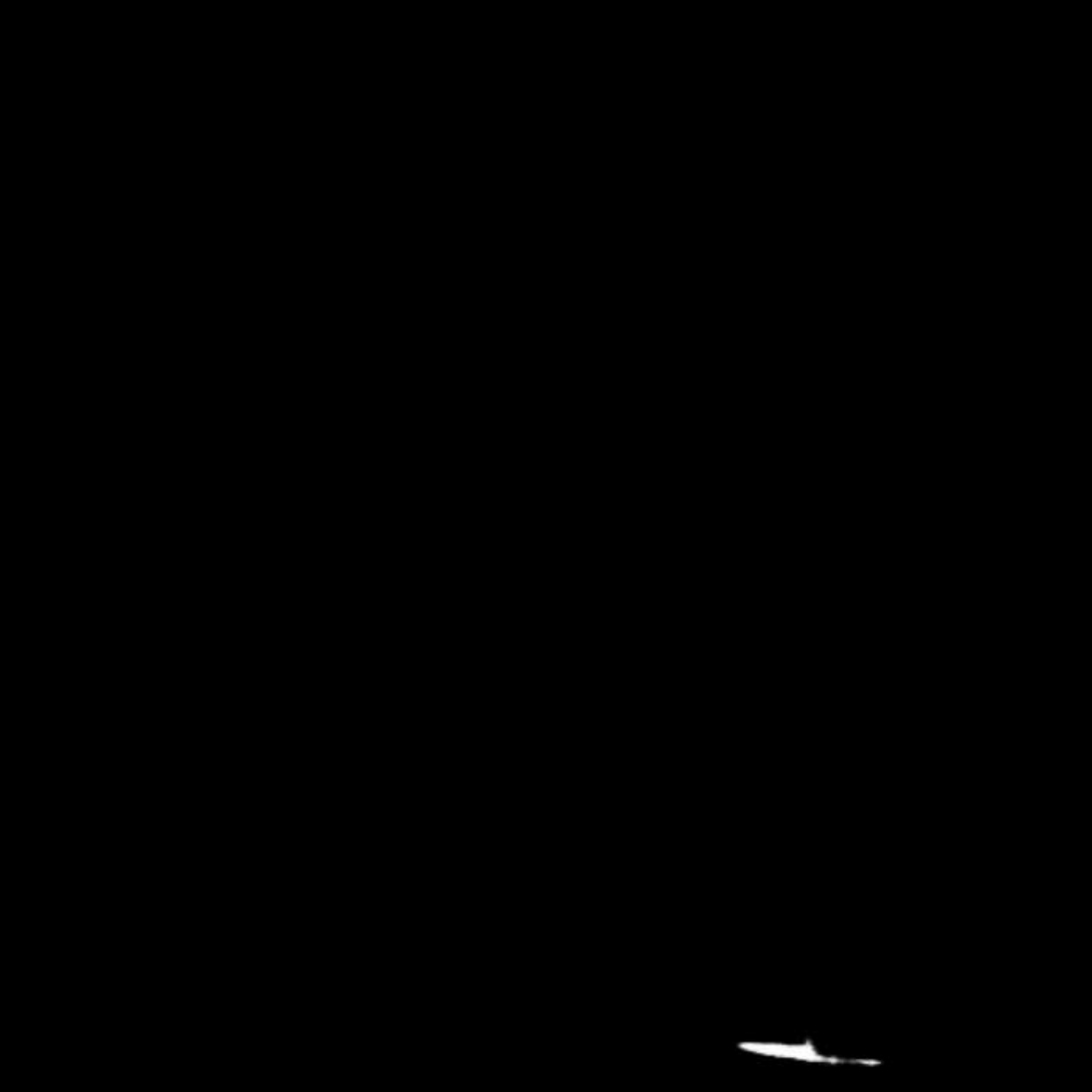} &
        \includegraphics[width=\linewidth]
            {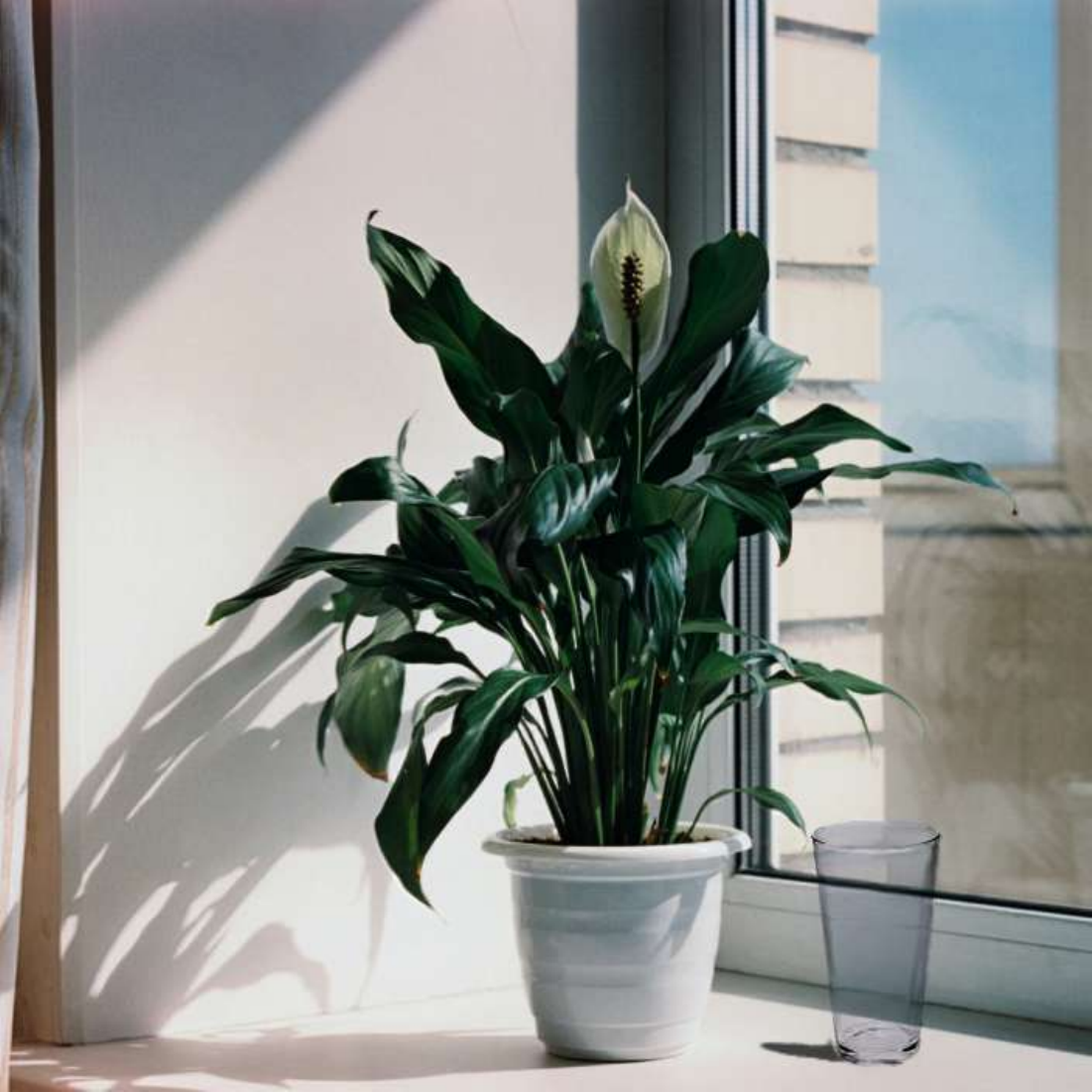}
    \end{tabularx}

    \caption{Representative failure cases of iPAD under
    ambiguous contact geometry, complex illumination,
    and reflective or transparent surfaces.}
    \label{fig:failure_cases}
\end{figure}

As illustrated in Fig.~\ref{fig:failure_cases}, inaccurate geometry or illumination estimates can produce unreliable coarse shadow priors, leading to errors in the final shadows.

\noindent\textbf{Ambiguous Contact.}\hspace{0.5em}%
Ambiguous object--receiver contact can lead to inaccurate receiver geometry and contact estimates, resulting in a misplaced or incomplete coarse shadow prior.

\noindent\textbf{Ambiguous Lighting.}\hspace{0.5em}%
Ambiguous illumination can lead to an inaccurate dominant light-direction estimate, producing a coarse shadow prior with an incorrect direction or extent.

\noindent\textbf{Reflection and Transparency.}\hspace{0.5em}%
Reflections and transparency can interfere with geometry and illumination estimation, resulting in unreliable coarse shadow priors.

These cases highlight the dependence of iPAD on the accuracy of upstream geometry and illumination estimates. Diffusion refinement may not fully compensate for substantial errors in the coarse shadow prior.

\section{Implementation Details}

\subsection{Physical Shadow Prior Construction}
\label{sec:physical_prior_impl}

For all experiments, input images are resized so that the maximum spatial dimension does not exceed 1024 pixels. The pixel-based parameters below are defined at this working resolution. We extract the largest external foreground contour and uniformly sample 240 points along its arc length. The foreground mask is dilated using an $81\times81$ kernel, and background points in the resulting ring are divided into lower and upper/side regions relative to the foreground bottom. These regions provide floor-like and wall-like receiver hypotheses, respectively. A local plane is fitted to each region using SVD when at least 80 valid 3D points are available.

The sampled contour points are lifted to 3D using the dense point map and projected onto each receiver plane along the estimated shadow direction. Intersections with $t\leq0$ are discarded. Configurations satisfying $|\mathbf{n}^{\top}\mathbf{d}|<10^{-6}$ are treated as near-parallel and excluded.

To compensate for residual geometric misalignment, we use an 8-pixel bottom band to identify bottom anchors and align the projected contour with the foreground. Each component of the translation is limited to $\pm0.35\max(H,W)$, where $H$ and $W$ denote the image height and width at the working resolution. We then estimate a 2D affine transformation from the original contour to the corrected projected contour using RANSAC, with an 8-pixel reprojection threshold, 2000 maximum iterations, a confidence level of 0.99, and 10 refinement iterations.

The estimated transformation is applied to the original foreground mask. A Gaussian blur with a kernel size of 5 is used for local edge smoothing; the global shadow layout is guided by the projected geometry. The floor-like and wall-like candidates are fused using a pixel-wise maximum, and the foreground region is excluded from the resulting prior. The deformation strength is fixed to 1.0, and all experiments use a random seed of 0.

\subsection{Geometry and Projection Details}
\label{sec:geometry_projection}

\noindent\textbf{Pixel-wise 2D--3D Correspondence.}\hspace{0.5em}%
MoGe-2 produces a dense point map $P\in\mathbb{R}^{H\times W\times3}$ with pixel-wise correspondence to the relit image $I_r$. A foreground contour location $(u_i,v_i)$ is lifted to 3D by retrieving the corresponding point $P(v_i,u_i)$. Non-finite points are excluded from subsequent geometric operations.

\noindent\textbf{Mapping Projected Points to Image Coordinates.}\hspace{0.5em}%
After ray--plane intersection, the projected contour points remain in the coordinate system of the MoGe-2 point map. We use the point map's 3D--2D correspondences to fit a per-scene affine projector, which provides an approximate mapping from the projected 3D points back to image coordinates. The resulting 2D contour guides the subsequent affine deformation of the foreground mask. Thus, the coarse shadow prior is constructed by warping the original mask rather than directly rasterizing the projected contour.

\noindent\textbf{Normal Representation for Reshading.}\hspace{0.5em}%
For foreground reshading, we combine MoGe-2-based foreground geometry cues with Omnidata background normal estimates to construct the normal representation. Together with the estimated spherical-harmonic illumination, this representation is used to reconstruct foreground shading under the target-scene illumination.

\end{document}